\documentclass[a4paper,fleqn]{cas-sc}
\usepackage{float}
\usepackage{pgfplots}
\usepgfplotslibrary{fillbetween}
\pgfplotsset{compat=1.18}
\definecolor{jcpblue}{RGB}{55,105,150}

\usepackage{xcolor}

\RenewDocumentCommand{\printorcid}{}{}
\usepackage{orcidlink}
\usepackage{algorithm}
\usepackage{graphicx}
\usepackage{booktabs}
\usepackage{multirow}
\usepackage[sort&compress]{natbib}
\usepackage{placeins}
\usepackage{algpseudocode}
\usepackage{caption}
\usepackage{makecell}
\usepackage{array}
\usepackage{pgfplots}
\usepackage{pgfplotstable}
\usepgfplotslibrary{groupplots}
\usepackage{comment}
\pgfplotsset{compat=1.18}
\def\tsc#1{\csdef{#1}{\textsc{\lowercase{#1}}\xspace}}
\tsc{WGM}
\tsc{QE}
\algnewcommand{\Input}{\item[\textbf{Input:}]}
\algnewcommand{\Output}{\item[\textbf{Output:}]}
\stmausetup{
    size=\large,
    weight=\mdseries,
    color=black,
    shape=\upshape
}

\stmaffsetup{
    size=\footnotesize,
    shape=\itshape,
    color=black,
    before=4pt,
    after=6pt
}

\begin{document}
\let\WriteBookmarks\relax
\def\floatpagepagefraction{1}
\def\textpagefraction{.001}

\shorttitle{}    

\shortauthors{S}  

\title [mode = title]{SVPINO: A Sensor-layout Variable Physics-informed Neural Operator for Spatial-temporal Electric Field Reconstruction} 



%

\author[1]{Shiyuan Piao}[orcid={0009-0001-6186-2769}]

\ead{s.piao@tue.nl}

\author[1]{Sebastian Mauricio Salas Laurens}[orcid={0009-0008-6734-8569}]

\author[1]{Amritam Das}[orcid={0000-0001-8494-8509}]

\author[1,2]{Roland Tóth}[orcid={0000-0001-7570-6129}]

\affiliation[1]{
    organization={Control Systems group, Department of Electrical Engineering,
                  Eindhoven University of Technology},
    city={Eindhoven},
    postcode={5600 MB},
    country={The Netherlands}
}

\affiliation[2]{
    organization={Systems and Control Lab, HUN-REN Institute for Computer Science and
Control},
    city={Budapest},
    postcode={1111},
    country={Hungary}
}

\cortext[1]{Corresponding author.}


\begin{abstract}
Reconstruction of electric fields plays an important role in the analysis, diagnosis, and monitoring of electromagnetic systems and especially in the characterization of their electromagnetic compatibility.
Recovering the full field only from sparse measurements is an open challenging task due to the limited sensor information and the complex spatial-temporal dynamics of physical fields. Recently, neural operator based models have been successfully applied in reconstruction problems of spatial physical phenomena. However, existing methods usually rely on a fixed sensor layout.
In practice, these methods provide pretrained models that may encounter previously unseen sensor layouts, resulting in large reconstruction errors. 
However, retraining these models for each new sensor layout is computationally expensive and often impractical.
Recent studies have explored neural operator based models for varying sensor configurations, but training neural operators using only sparse measurements data from only a limited number of sensor layouts remains challenging due to the lack of information to achieve generalization to unseen layouts. 
To this end, we propose a sensor-layout variable physics-informed neural operator (SVPINO), which can handle sparse measurements from varying sensor layouts.
The proposed SVPINO, primarily formulated for electric field reconstruction,  encodes the measurements and corresponding spatial-temporal coordinates into latent representations, which are then fused by a permutation-invariant attention based aggregation mechanism.
In order to achieve training with sparse measurements data from a single sensor layout, we propose a physics-consistent data augmentation process that generates pseudo-measurements.
When the pseudo-measurements are taken as the input of the SVPINO, the model is constrained to satisfy the measurements and underlying physics by minimizing physics-consistent data augmentation loss functions. The effectiveness of SVPINO is demonstrated in 1D and 2D numerical cases and also validated in 2D cases with complex geometry and partially unknown boundary conditions. The results show that, although the SVPINO is only trained on sparse measurement data from a single sensor layout, it shows great generalization ability to new measurements and unseen sensor layouts.

\end{abstract}




\maketitle

\section{Introduction}\label{}
Reconstruction of  electric fields is an essential task in  electromagnetic compatibility analysis \cite{han2025field, zhang2024time}, antenna diagnosis \cite{strahnz2024electric}, monitoring of wireless communication systems \cite{mallik2022towards}, and establishing digital twins \cite{ding2025research}.
The dynamics of the electric field are governed by wave equations derived from Maxwell's equations. Numerical solvers, such as the finite-difference time-domain method \cite{taflove2005computational}, the finite element method \cite{jin2015finite}, and the finite integration technique \cite{cooke2006finite}, are commonly used for electric field simulations. Essentially, these are methods for solving the initial-boundary value problems of wave equations. However, in many measurement-driven reconstruction problems in which initial conditions or boundary conditions are typically not available, these methods need iterative solutions \cite{chiang2015estimation,kilicc2015solution}, resulting in considerable computational cost. 

Recently, advances in scientific machine learning (SciML) have introduced a promising new paradigm for the problem of field reconstruction, such as in fluid dynamics \cite{shu2023physics,zhang2025operator,dou2025flow,dang2026deep}, thermodynamics \cite{li2022thermal, zhao2024recfno}, and electromagnetics \cite{liu2024physics, zhang2026physics}. Operator learning is one of the prominent methods that has recently received much attention in physical field reconstruction problems. 
Operator learning aims to learn the mapping between the measurements and the full physical field.
Hence, there is no need to retrain the model when obtaining new measurements.
Some classic neural operator architectures for operator learning such as the deep operator network (DeepONet) \cite{lu2021learning}, the Fourier neural operator (FNO) \cite{li2020fourier} have proven their effectiveness in field reconstruction problems. 
Zhao et al. \cite{zhao2024recfno} introduced RecFNO, an FNO-based approach that learns mappings from sparse observations to full flow and heat fields in an infinite-dimensional function space.
In \cite{dang2026deep}, a method called FLRONet, which combines DeepONet and FNO, is proposed to reconstruct a fluid flow field.  By combining the advantages of two structures, it can ensure continuous time reconstruction even when the target resolution of the fluid field changes. 

Most of the neural operator based field reconstruction methods still have the limitation that the number and location of sensors must be the same in both training and testing data \cite{prasthofer2022variable} and the eventual application, which is difficult to ensure in many practical applications. Recently, some research has been conducted to overcome this limitation.
Variable-Input Deep Operator Networks (VIDON) \cite{prasthofer2022variable} and Set-Based Operator Network  (SetONet) \cite{tretiakov2025setonet} are the neural operator architectures that can generalize to different sensor configurations. 
The core idea behind achieving this generalization is to encode sensor measurements into a disordered set of latent variables and then extract global information by permutation-invariant aggregation. This enables the model to adapt to changes in sensor location or number. Even if the location or number of sensors changes, the model can still effectively aggregate measurement information and maintain stable reconstruction performance.  In addition, several studies have also explored neural operators with varying sensor configurations.
Zhang et al. \cite{zhang2025operator} proposed an energy transformer-based operator learning framework for flow fields reconstruction, in which the full field is divided into patches with the same size and the neural operator learns the mapping from the masked observed patches to the full field. 
Bahmani et al. proposed a resolution independent neural operator \cite{bahmani2025resolution} to handle the varying sensors configurations by learning the mapping between coefficients of
the input basis functions to the coefficients of the output basis functions.
In \cite{rap2025traffic},  an extension of VIDON is proposed to handle time-varying sensor locations and incorporate uncertainty quantification.
Ma et al. \cite{ma2026deep} proposed the UQ-SONet, a deep set based operator learning framework with uncertainty quantification, for the varying sensor numbers and locations of the input sensors.


However, most of these methods are purely data-driven approaches that require large amounts of full physical field data.
The full physical field data is typically available only from high-fidelity simulations, which have highly significant computational cost. 
Furthermore, training these data-driven neural operators requires that the datasets adequately cover the potential operational conditions and  ranges  that may occur in our target scenarios to ensure the effectiveness of the model. 
In other words, the training dataset needs to cover the target function space sufficiently, where the neural operator will be defined \cite{queiruga2025interpretability,jin2026v2rho}.
Nevertheless, for some field reconstruction problems, if we do not know such a prior information of the target function space, the trained neural operator model may encounter "out-of-distribution" (OOD) problems \cite{zhu2023reliable} in the validation or application stages.
We might be able to alleviate this problem through training the model on measured electric field data.
However, training purely data-driven neural operators using measured data is still challenging, since, in practice, measuring the  full physical field data is not possible  and only sparse measurements are available. 
Furthermore, obtaining sufficient measurement data with varying sensor layouts by measuring in the spatial-temporal domain may also be challenging in many practical settings.
To this end, we propose a sensor-layout variable physics-informed neural operator (SVPINO), a novel approach for spatial-temporal electric field reconstruction with sparse measurements and limited sensor layouts. Our contributions are summarized as follows.

\begin{itemize}
    \item We introduce the sensor-layout variable physics-informed neural operator (SVPINO), a novel operator learning structure for spatial-temporal field reconstruction, enabling reconstruction of the field from sparse measurements with varying sensor layouts and number of sensors.

    \item We incorporate physics-informed learning into the electric field reconstruction framework of SVPINO, enabling the model to be trained without full electric field  data.
    
    \item To enable training on a sparse measurement dataset with a single sensor layout, we propose a physics-consistent data augmentation learning strategy, allowing the model to generalize to new measurements and unseen sensor layouts.

    \item The proposed model is validated in several electric field reconstruction problems. 
    Even if the proposed SVPINO is trained with sparse measurement data with a single sensor layout and the results show excellent generalization performance of the reconstruction for new measurements and unseen sensor layouts. The robustness of SVPINO to noisy measurements and missing sensors is also validated.
\end{itemize}

The rest of the paper is organized as follows. In Section \ref{PRE}, the governing equations of the electric field and the formulation of reconstruction problems are presented.  In Section \ref{SVPINO}, the SVPINO model and the corresponding physics-informed training algorithm with physics-consistent data augmentation are introduced. The numerical results of the proposed SVPINO in the 1D and 2D electric field reconstruction problems are shown in Section \ref{Res}. In Section \ref{FIN}, we conclude the paper and discuss the possible directions for future research.

\section{Preliminaries}\label{PRE}
\subsection{Wave equations}\label{}
In this work, we consider electric fields, which are governed by the following source-free and lossless wave equations with initial and boundary conditions:
\begin{equation}
\label{eq:wave}
\begin{cases}
\nabla^2 {E}(\boldsymbol{x},t) - \mu \varepsilon\dfrac{\partial^2 {E}(\boldsymbol{x},t)}{\partial t^2}=0,
& \boldsymbol{x}\in\Omega,t \in \mathbb{R}^{+}, \\[6pt]
{E}(\boldsymbol{x},0)=f(\boldsymbol{x}),
& \boldsymbol{x}\in\Omega, \\[6pt]
{E}(\boldsymbol{x},t)=g(\boldsymbol{x}, t),
& \boldsymbol{x}\in\partial\Omega, t\in \mathbb{R}^{+}.
\end{cases}
\end{equation}

Here, ${E}(\boldsymbol{x},t)$ denotes the electric field,
$\varepsilon$ denotes the permittivity, and $\mu$ denotes the permeability.
The initial condition is given by $f$,
while the boundary condition is defined by $g$. 
The $\Omega$ is the computational domain and $\partial\Omega \subset \mathbb{R}^n $ is its boundary.

\subsection{Problem formulation}\label{}
We denote the sparse measurement within the time window $[0,T]$ by $\mathbf{E}_\mathcal{S}=\big[\boldsymbol{E}_\mathcal{S}(t_1),\dots,\boldsymbol{E}_\mathcal{S}(t_n)\big]\in\mathbb{R}^{m\times n}$,
where $\boldsymbol{E}_\mathcal{S}(t_j)=(E_{1,j},\dots,E_{m,j})^{\top}$ and $E_{i,j}=E(\boldsymbol{x}_i,t_j)$.
Here,  $\mathcal{S}=\{\boldsymbol{x}_i\}_{i=1}^{m}$ denotes the layout of the sensors, $m$ is the number of sensors, $\boldsymbol{x}_i \in \Omega\subset\mathbb{R}^d$, $t_j=t_s \cdot j  \in\mathcal{T}$ denotes the discrete sampling instants $\mathcal{T}=\{t_1,t_2,\ldots,t_n\}\subset[0,T]$,
and $t_s$ denotes the sampling interval. 
Let $\mathscr{E}$ denote the function space that contains the solution of Eq.~\eqref{eq:wave} and $\mathcal{H}_\mathcal{S}$ denote the measurement operator that maps the continuous function of the electric field to a finite set of sparse measurements with a sensor layout $\mathcal{S}$:
\begin{equation}
\mathcal{H}_\mathcal{S}:\mathscr{E}\to\mathbb{R}^{m},
\qquad
\boldsymbol{Y}_\mathcal{S}(t_j)=\mathcal{H}_\mathcal{S}\big(E(\cdot,t_j)\big)+\boldsymbol{\eta}(t_j)
=\boldsymbol{E}_\mathcal{S}(t_j)+\boldsymbol{\eta}(t_j),
\qquad j=1,\dots,n,
\end{equation}
where 
$\boldsymbol{\eta}(t_j) \in \mathbb{R}^m$ denotes measurement noise,
$\boldsymbol{Y}_\mathcal{S}(t_j)=(Y_{1,j},\dots,Y_{m,j})^{\top}$, and $Y_{i,j}=E_{i,j}+\eta_{i,j}$.
If exists, we denote the reconstruction operator by $\mathcal{G}_\mathcal{S}$, which is the inverse of the measurement operator $\mathcal{H}_\mathcal{S}$.
\begin{equation}
\mathcal{G}_\mathcal{S}:(\mathbb{R}^{m})^{n}\to\mathscr{E},
\qquad
\big(\boldsymbol{Y}_{\mathcal{S}}(t_1),\dots,
\boldsymbol{Y}_{\mathcal{S}}(t_n)\big)
\mapsto E(\cdot,\cdot)\big|_{\Omega\times[0,T]}.
\end{equation}
Our objective is to approximate the reconstruction operator $\mathcal{G}_\mathcal{S}$ using a deep neural operator. Unlike traditional deep neural operators that require measurements from fixed layout sensors, we propose a variable layout deep neural operator:
\begin{equation}
\mathcal{G}_{\theta}:\big(\mathbf{Y}_\mathcal{S},\mathcal{S},\mathcal{T}\big)\mapsto\hat{E}(\cdot,\cdot)\big|_{\Omega\times[0,T]}.
\end{equation}
Given a sensor layout \(\mathcal{S}\) and the corresponding measurements $\mathbf{Y}_\mathcal{S}=\big[\boldsymbol{Y}_\mathcal{S}(t_1),\dots,\boldsymbol{Y}_\mathcal{S}(t_n)\big]$, the proposed operator SVPINO aims to learn the mapping from sparse measurements to a continuous function.
\begin{equation}\label{RE-O}
\hat{{E}}(\boldsymbol{x},t)
=
\mathcal{G}_{\theta}
\left(
\mathbf{Y}_\mathcal{S},\mathcal{S},\mathcal{T}
\right)(\boldsymbol{x},t)
\qquad
(\boldsymbol{x},t)\in\Omega\times[0,T].
\end{equation}

\subsection{Neural Operator}\label{}
In this section, we introduce several existing concepts upon which the proposed model is built, including the DeepONet architecture, nonlinear manifold decoders for neural operators, and permutation-invariant aggregation of sets.
\subsubsection{DeepONet}\label{}
Motivated by universal approximation theory for operators \cite{chen1995universal}, DeepONet \cite{lu2021learning} was proposed by Lu et al., which consists of a branch network and a trunk network. 
In the considered field reconstruction problem, the branch network encodes the sparse field measurements $\mathbf{Y}_\mathcal{S}=\big[\boldsymbol{Y}_\mathcal{S}(t_1),\dots,\boldsymbol{Y}_\mathcal{S}(t_n)\big]$
and the trunk network takes the query coordinates $(\boldsymbol{x},t)$ as input; after an inner product, the DeepONet eventually outputs the value of the field at the query coordinates $(\boldsymbol{x},t)$.
\begin{equation} \label{deeponet}
\hat{E}(\boldsymbol{x},t)=\mathcal{G}_{\theta}(\mathbf{Y}_\mathcal{S})(\boldsymbol{x},t)
=
\sum_{k=1}^{p}
\underbrace{b_k\left(\mathbf{Y}_\mathcal{S}\right)}_{\text{branch}}
\,
\underbrace{a_k(\boldsymbol{x},t)}_{\text{trunk}}
+
b_0,
\quad
(\boldsymbol{x},t)\in\Omega\times[0,T].
\end{equation}
This kind of structure allows DeepONet to construct continuous solution functions based on discrete field measurements values.

\begin{figure}
	\centering
	\includegraphics[width=.6\textwidth]{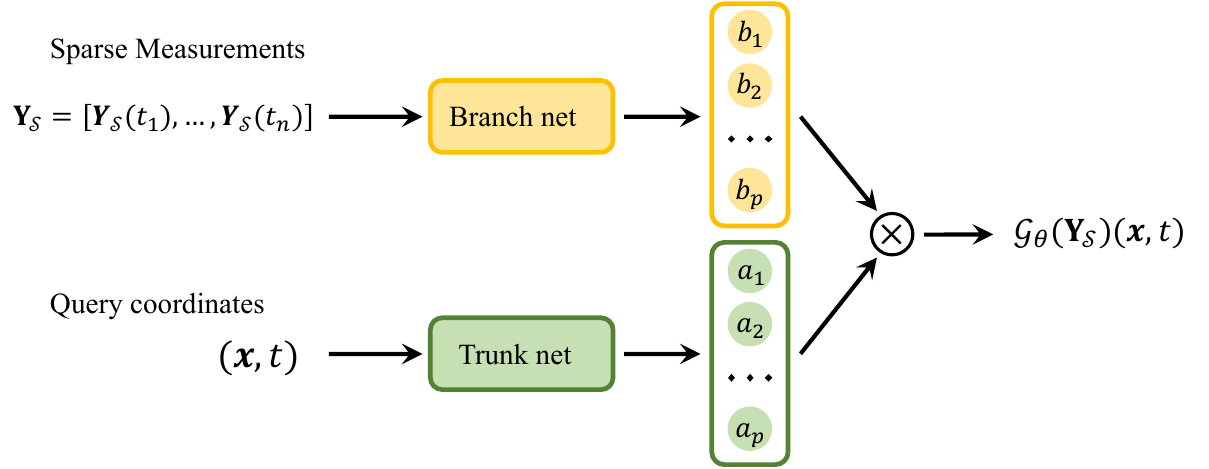}
	\caption{Architecture of DeepONet for field reconstruction.}
	\label{fig:deeponet}
\end{figure}

\subsubsection{Nonlinear manifold decoder}\label{}
Seidman et al. \cite{seidman2022nomad} formulated an operator learning manifold hypothesis, based on which they proposed the structure of nonlinear manifold decoders for operator learning (NOMAD).
The Operator Learning Manifold Hypothesis states that the outputs of a target operator 
may concentrate near a low-dimensional manifold in the output function space. 
Let $L^2(\mathcal{X})$ denote the Hilbert space defined as
\begin{equation}
L^2(\mathcal{X})=
\left\{
f:\mathcal{X}\to\mathbb{R}
\ \middle|\
\|f\|_{L^2}^2:=
\int_\mathcal{X}|f(x)|^2\,\mathrm{d}x<\infty
\right\}.
\end{equation}
Specifically, for a probability \(\mu\) on \(L^2(\mathcal{X})\) and a target operator 
\(\mathcal{G}:L^2(\mathcal{X})\rightarrow L^2(\mathcal{Y})\), there may exist a \(p\)-dimensional manifold 
\(\mathcal{M}\subset L^2(\mathcal{Y})\) and an open subset 
\(\mathcal{O}\subset \mathcal{M}\) such that
\begin{equation}
\mathbb{E}_{u\sim \mu}
\left[
\inf_{v\in \mathcal{O}}
\left\|
\mathcal{G}(u)-v
\right\|_{L^2}^{2}
\right]
\leq \varepsilon,
\label{eq:operator_learning_manifold_hypothesis}
\end{equation}
where $u\in L^2(X)$ denotes an input function
and $\mu$ is a probability measure on $L^2(X)$.
This assumption motivates nonlinear manifold decoders that learn a function-to-function map 
on the output solution manifold, which is formally very similar to the idea of the conditional neural field \cite{wang2024bridging}.
For our field reconstruction problem, the input of the neural operator is discrete field measurements $\mathbf{Y}_\mathcal{S}=\big[\boldsymbol{Y}_\mathcal{S}(t_1),\dots,\boldsymbol{Y}_\mathcal{S}(t_n)\big]$ and the output is a continuous function $E(\boldsymbol{x},t)$.
Therefore, the nonlinear decoder-based neural operator for field reconstruction can be expressed as
\begin{equation}
\hat{E}(\boldsymbol{x},t)=\mathcal{G}_{\theta}(\mathbf{Y}_\mathcal{S})(\boldsymbol{x},t)=f_{\theta}\big(\mathcal{B}_{\theta}(\mathbf{Y}_\mathcal{S}),(\boldsymbol{x},t)\big),
\label{eq:model}
\end{equation}
where $\mathcal{B}_{\theta}:\mathbb{R}^{m\times n}\to\mathbb{R}^{p}$ encodes the discrete measurements and the nonlinear decoder $f_{\theta}$ predicts the field value at an arbitrary query point $(\boldsymbol{x},t)$.

\subsubsection{Permutation-invariant aggregation of sets}\label{}
Permutation-invariant aggregation of sets is essential to achieve generalization across different sensor configurations. 
Let $Z=\left\{\mathbf{z}_{1},\mathbf{z}_{2},...,\mathbf{z}_{m}\right\}$ denote the set of encoded information from the $m$ sensors. The permutation-invariant  aggregation of information from a sensors can be expressed as

\begin{equation}
\mathcal{A}
\left(\left\{
\mathbf{z}_{1},\ldots,\mathbf{z}_{m}\right\}
\right)
=\mathcal{A}
\left(\left\{
\mathbf{z}_{\pi(1)},\ldots,\mathbf{z}_{\pi(m)}\right\}
\right)
,
\end{equation}
where $\pi$ denotes any permutation of the indices $\left\{1,2,...,m\right\}$ and $\mathcal{A}$ is an aggregation operator, which can typically be the sum aggregation\cite{tretiakov2025setonet,zaheer2017deep}, the mean aggregation \cite{tretiakov2025setonet,chiu2025context} or the attention-based aggregation\cite{prasthofer2022variable,tretiakov2025setonet}.
The sum and mean aggregation operator compute the sum and average of $\left\{\mathbf{z}_{1},\ldots,\mathbf{z}_{m}\right\}$, while the attention-based aggregation operator computes the weighted sum through a learnable attention mechanism.

\section{Proposed model: Sensor-layout variable physics-informed neural operator}\label{SVPINO}
\begin{figure}[pos=H]
	\centering
	\includegraphics[width=0.85\textwidth]{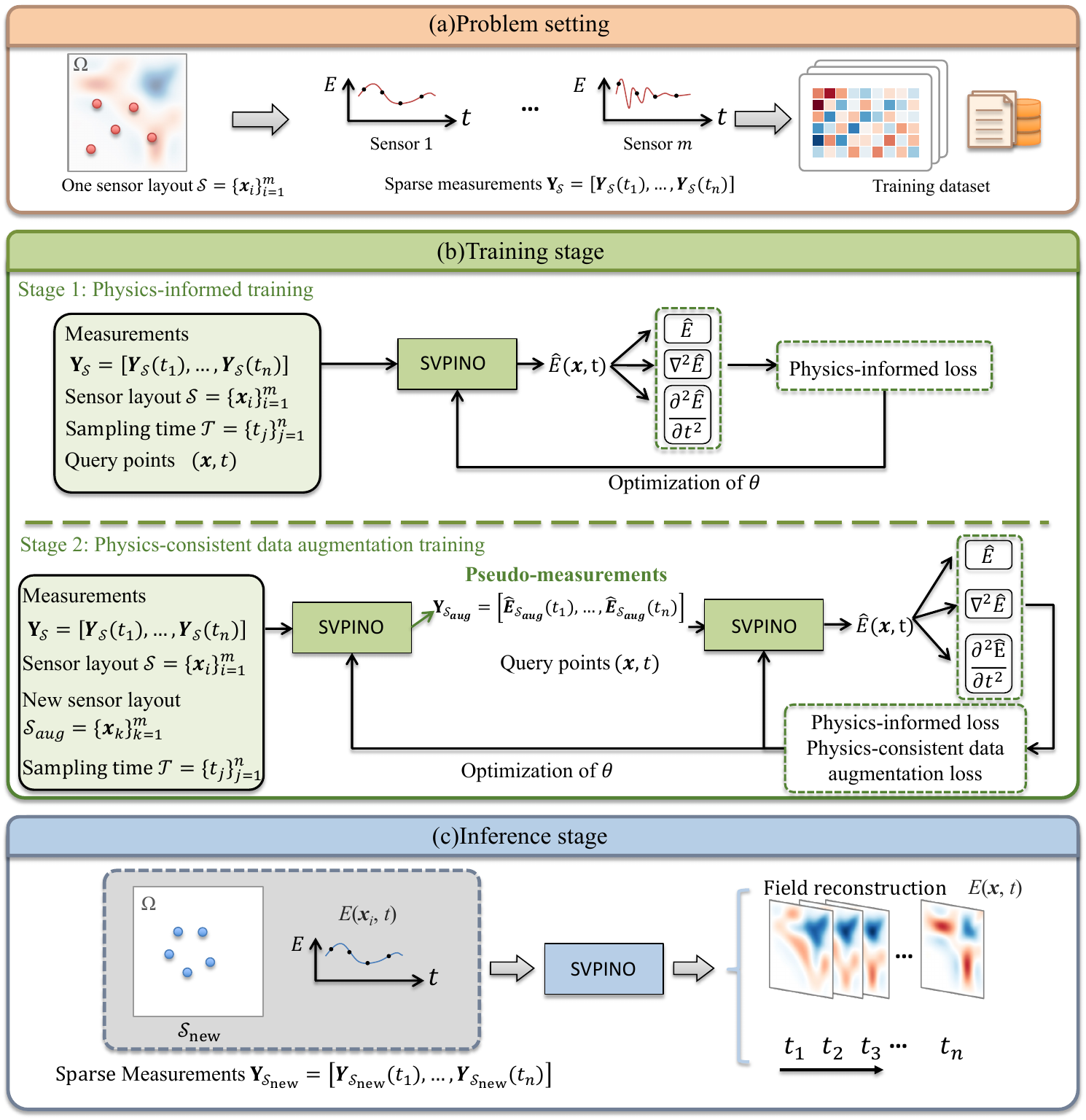}
	\caption{A schematic view of the SVPINO.}
	\label{fig:schematic}
\end{figure}

In this section, we introduce the sensor-layout variable physics-informed neural operator (SVPINO) for electric field reconstruction. We designed an attention based structure for SVPINO to overcome the limitation that classic neural operator models suffer from the varying sensors configuration. In addition, we propose a physics-informed training strategy that enables the model to be trained on data from fixed sensors and to generalize to new measurements and sensor layouts. A schematic representation of SVPINO for electric field reconstruction 
based on sparse measurements is shown in Fig. \ref{fig:schematic}.

\subsection{Architecture of SVPINO}\label{}
\begin{figure}
	\centering
	\includegraphics[width=\textwidth]{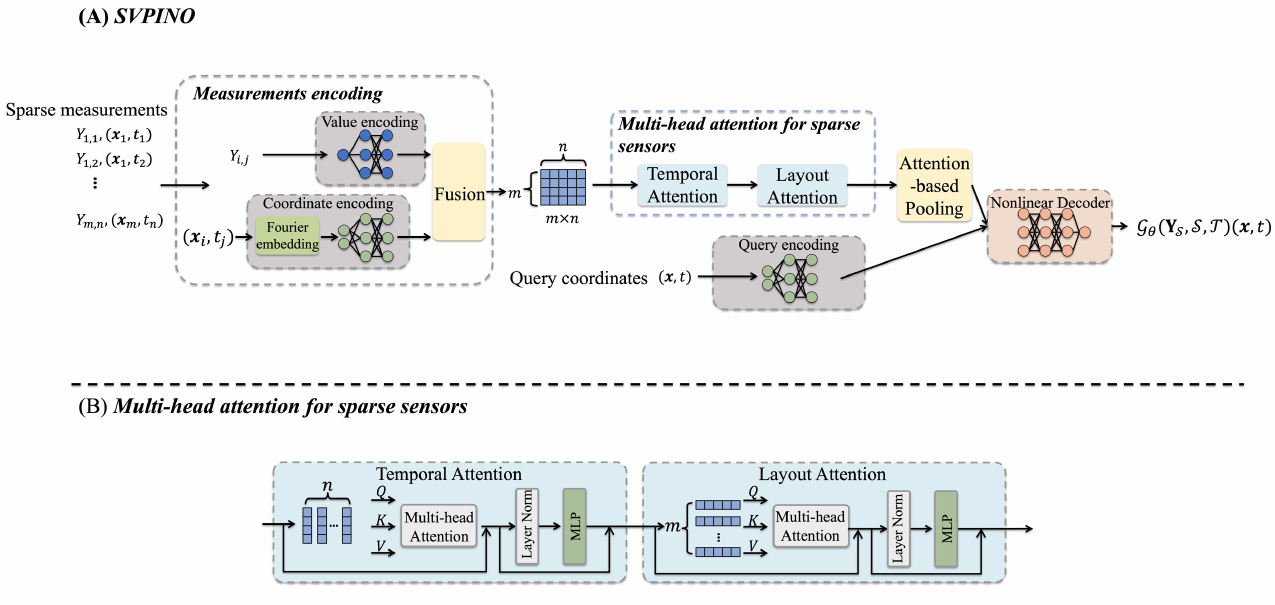}
	\caption{The architecture of the proposed SVPINO.}
	\label{fig:model}
\end{figure}

\textbf{Encoder-decoder based neural operator.}
We propose an encoder-decoder based neural operator named SVPINO for electric field reconstruction.
The architecture of SVPINO is shown in Fig. \ref{fig:model}.
It retains the branch network and trunk network encoding structure, as in DeepONet.  
However, it uses a nonlinear decoder instead of a linear decoder.  
In branch net, measurements $Y_{i,j}$ and corresponding coordinates $\left(\boldsymbol{x}_i, t_j\right)$ are encoded separately by two multilayer perceptrons (MLP) $\psi_V$ and $\psi_C$, respectively.
\begin{equation}
\psi_V: \mathbb{R}\rightarrow \mathbb{R}^{d_{l}}: Y_{i,j} \mapsto \psi_V(Y_{i,j}),
\end{equation}
\begin{equation}
\psi_C: \mathbb{R}^{d+1}\rightarrow \mathbb{R}^{d_{l}}: \left(\boldsymbol{x}_i, t_j\right) \mapsto \psi_C\left(\boldsymbol{x}_i, t_j\right),
\end{equation}
where $d_{l}$ denotes the dimension of the latent feature space.
The encoded latent features are then further encoded by an MLP $\varphi$.
\begin{equation}
\varphi: \mathbb{R}^{d_{l}}\times\mathbb{R}^{d_{l}}\rightarrow \mathbb{R}^{d_{l}}: \left(\psi_V\left(Y_{i,j}\right),\psi_C\left(\boldsymbol{x}_i, t_j\right)\right) \mapsto \varphi\left(\left(\psi_V\left(Y_{i,j}\right),\psi_C\left(\boldsymbol{x}_i, t_j\right)\right)\right).
\end{equation}
Then, we can define the encoding of the measurement set by

\begin{equation}
\Psi_a : 
\mathbb{R}^{mn}
\times
\mathbb{R}^{mn \times (d+1)}
\rightarrow
\mathbb{R}^{mn  \times d_l}:
\big\{\big(Y_{i,j},(\boldsymbol{x}_i,t_j)\big)\big\}_{i,j=1}^{m,n }
\mapsto
\left\{
\varphi
\left(
\psi_V(Y_{i,j}),
\psi_C(\boldsymbol{x}_i,t_j)
\right)
\right\}_{i,j=1}^{m,n }.
\end{equation}
In the trunk net, the query coordinate $(\boldsymbol{x},t)$ is also encoded by an MLP $\psi_Q$.
\begin{equation}
\psi_Q: \mathbb{R}^{d+1}\rightarrow \mathbb{R}^{d_{q}}: (\boldsymbol{x}, t) \mapsto \psi_Q(\boldsymbol{x}, t),
\end{equation}
where $d_q$ denotes the latent representation dimension of the query coordinates.

\textbf{Fourier embedding layer for spatial-temporal coordinates.} As illustrated in Fig. \ref{fig:model} (A), to improve the ability of model to capture variations in sampling locations, the coordinate encoder $\psi_C$ contains a Fourier embedding layer that transforms spatial-temporal coordinates to high dimensional sinusoidal representations. Following the Fourier feature mapping approach \cite{tancik2020fourier}, the spatial and temporal coordinates $(\boldsymbol{x},t)$ are separately encoded as follows:
\begin{equation}
\Phi_{\mathrm{F}}: \mathbb{R}^{d+1} \rightarrow \mathbb{R}^{d_F} ,
    \qquad
    \Phi_{\mathrm{F}}(\boldsymbol{x},t)
    =\big[\sin(\mathbf{A}\boldsymbol{x} ),\; \cos(\mathbf{A}\boldsymbol{x} ),\; \sin(\mathbf{B} t),\; \cos(\mathbf{B} t)\big],
\end{equation}
where $\mathbf{A}\in\mathbb{R}^{d_s\times d}$ and $\mathbf{B}\in\mathbb{R}^{d_t\times 1}$ denote the non-trainable spatial and temporal frequency vectors, respectively. The dimension of the embedded coordinates is $d_F=2d_s\times d + 2d_t$.

\textbf{Multi-head attention for spatial-temporal sparse measurement.}
To address the challenges of spatial-temporal sparse measurement, we design a multi-head attention based structure for sparse sensors, which consists of a temporal attention and a layout attention.  
As illustrated in Fig. \ref{fig:model}, attention is applied along one axis at a time on the latent representation of  measurements $l\in \mathbb{R}^{m\times n\times d_l}$. In the temporal attention block, the multi-head attention mixes information across the time window while keeping each sensor independent. Specifically, for each sensor, multi-head self-attention  is conducted across the $n$ time steps of the measurements:

\begin{equation}\label{MHA1}
\operatorname{multi-head}(\mathbf{Q},\mathbf{K},\mathbf{V})
=
\operatorname{concat}\left(\mathbf{O}_1,\ldots,\mathbf{O}_{N_{\mathrm{head}}}\right)\mathbf{W}^{\mathrm{O}},
\end{equation}
\begin{equation}\label{MHA2}
\mathbf{O}_j
=
\operatorname{softmax}
\left(
\frac{
\mathbf{Q}_j
\mathbf{K}_j^{\top}}
{\sqrt{d_{l}}}
\right)\mathbf{V}_j\,
\end{equation}
\begin{equation}\label{MHA3}
\mathbf{Q}_j=\mathbf{X}\mathbf{W}_j^{Q},~
\mathbf{K}_j=\mathbf{X}\mathbf{W}_j^{K},~
\mathbf{V}_j=\mathbf{X}\mathbf{W}_j^{V},
\end{equation}
where $1\leq j \leq N_{\mathrm{head}}$ denotes the index of the head, $\mathbf{X}=\left\{\varphi\left(Y_{i,1},\left(\boldsymbol{x}_i,t_1\right)\right),\varphi\left(Y_{i,2},\left(\boldsymbol{x}_i,t_2\right)\right)...\varphi\left(Y_{i,n},\left(\boldsymbol{x}_i,t_n\right)\right)\right\}\in \mathbb{R}^{n\times d_l}$ is the latent representation of the measurements, and $\mathrm{concat}(\cdot)$ denotes the concatenation all attention outputs. $\mathbf{W}_j^{Q},\mathbf{W}_j^{K},\mathbf{W}_j^{V} \in \mathbb{R}^{d_l \times d_l}$ are learnable parameters.
In the layout attention block, the multi-head attention mechanism defined by \eqref{MHA1} and  \eqref{MHA2} is applied along the sensor dimension; hence, $\mathbf{Q},\mathbf{K},\mathbf{V}\in\mathbb{R}^{m\times d_l}$.

\textbf{Attention based pooling.} 
In SVPINO, attention based pooling is employed to achieve permutation-invariant aggregation of sparse measurement information.
Let $\mathbf{P}\in \mathbb{R}^{mn \times d_l}$ denote the set of sparse measurement latent representations.
The multi-head attention based pooling is conducted by:

\begin{equation}\label{MHP1}
\operatorname{multi-head~pooling}(\mathbf{Q},\mathbf{K},\mathbf{V})
=
\operatorname{concat}\left(\mathbf{O}_1^\mathrm{P},\ldots,\mathbf{O}_{N_{\mathrm{head}}}^\mathrm{P}\right)\mathbf{W}^{\mathrm{OP}},
\end{equation}
\begin{equation}\label{MHP2}
\mathbf{O}_j^\mathrm{P}
=
\operatorname{softmax}
\left(
\frac{
\mathbf{Q}_j^\mathrm{L}
{\mathbf{K}_j^\mathrm{P}}^{\top}}
{\sqrt{d_{l}}}
\right)\mathbf{V}_j\,
\end{equation}
\begin{equation}\label{MHP3}
\mathbf{K}_j^\mathrm{P}=\mathbf{P}\mathbf{W}_j^{\mathrm{PK}},~
\mathbf{V}_j^\mathrm{P}=\mathbf{P}\mathbf{W}_j^{\mathrm{VP}},
\end{equation}
where $1\leq j \leq N_{\mathrm{head}}$ is the index of the head,
$\mathbf{Q}_j^\mathrm{L} \in \mathbb{R}^{N_{\mathrm{pool}} \times d_l}$ denotes the learnable latent queries of the $j$ th head,
and $\mathbf{W}_j^{\mathrm{PK}},\mathbf{W}_j^{\mathrm{VP}} \in \mathbb{R}^{d_l \times d_l}$ are learnable parameters; hence,$\mathbf{K}_j^\mathrm{P},\mathbf{V}_j^\mathrm{P} \in \mathbb{R}^{mn \times d_l}$.
The output of the attention based pooling block is fed into a nonlinear decoder together with latent representation of the query coordinates to predict the electric field at the query location.

\subsection{Physics-informed learning for electric field Reconstruction}\label{}
Next, building on the network structure  introduced in the previous section,  we formulate a physics-informed learning approach for electric field reconstruction. The objective function to be minimized during the learning process is given as 
\begin{equation}\label{eq:loss}
\mathcal{L}_{PI}(\theta)
=
\lambda_r \mathcal{L}_r(\theta)
+
\lambda_b \mathcal{L}_b(\theta)
+
\lambda_d \mathcal{L}_d(\theta),
\end{equation}

\begin{equation}
\lambda_r \mathcal{L}_r(\theta)
=
\frac{1}{N_r}
\sum_{i=1}^{N_r}
\left\|
\nabla^2 \mathcal{G}_{\theta}
\left(
\mathbf{Y}_{\mathcal{S}},\mathcal{S},\mathcal{T}
\right)(\boldsymbol{x}_i,t_i)
-
\mu \varepsilon
\frac{
\partial^2 \mathcal{G}_{\theta}
\left(
\mathbf{Y}_{\mathcal{S}},\mathcal{S},\mathcal{T}
\right)(\boldsymbol{x}_i,t_i)
}{
\partial t^2
}
\right\|_2^2,
\end{equation}

\begin{equation}
\lambda_b \mathcal{L}_b(\theta)
=
\frac{1}{N_b}
\sum_{i=1}^{N_b}
\left\|
\mathcal{G}_{\theta}
\left(
\mathbf{Y}_{\mathcal{S}},\mathcal{S},\mathcal{T} 
\right)(\boldsymbol{x}_i,t_i)
-
g(\boldsymbol{x}_i,t_i)
\right\|_2^2,
\end{equation}

\begin{equation}
\label{eq:data}
\lambda_d \mathcal{L}_d(\theta)
=
\frac{1}{m n}
\sum_{i=1}^{m}
\sum_{j=1}^{n}
\left\|
\mathcal{G}_{\theta}
\left(
\mathbf{Y}_{\mathcal{S}} ,\mathcal{S},\mathcal{T}
\right)(\boldsymbol{x}_i,t_j)
-
E(\boldsymbol{x}_i,t_j)
\right\|_2^2,
\end{equation}
where $\mathcal{L}_r$, $\mathcal{L}_b$, and $\mathcal{L}_d$ are the wave equation residual loss, boundary condition loss, and measurement loss, respectively. 
$N_r$, $N_b$, and $N_m$ are the numbers of collocation points, boundary points, and measurement points. 
The $\lambda_r$, $\lambda_b$, and $\lambda_d$ are the weights of each loss term. To be able to learn operator accurately, we use a "warm-up" strategy to adjust the weights $\lambda_r$ during the training process.
The weights $\lambda_b$ and $\lambda_d$ are fixed at $1$, while $\lambda_r$ increases exponentially from $10^{-3}$ to $4$ and is subsequently remains constant.

\subsection{Physics-consistent data augmentation learning}\label{}
By minimizing the loss function in Eq. \eqref{eq:loss}, the model can be trained to generalize to different measurements using only the sparse measurement dataset. Nevertheless, when the data set contains only a single layout, the model often cannot generalize to unseen sensor layouts. To address this issue, we propose a training strategy with physics-consistent data augmentation.
The overall training algorithm is summarized in \hyperref[alg:general_training]{Algorithm~\ref*{alg:general_training}}.

The training of the model can be divided into two steps. In the first stage, the optimization objective is based on Eq. \eqref{eq:loss}. In the second stage, a physics-consistent data augmentation loss function is introduced:

\begin{equation}
\mathcal{L}_{aug} 
=
\lambda_r^{aug} \mathcal{L}_r^{aug}(\theta)
+
\lambda_b^{aug} \mathcal{L}_b^{aug}(\theta)
+
\lambda_d^{aug} \mathcal{L}_d^{aug}(\theta),
\end{equation}

\begin{equation}
\lambda_r^{aug} \mathcal{L}_r^{aug}(\theta)
=
\frac{1}{N_rq}
\sum_{k=1}^{q}
\sum_{i=1}^{N_r}
\left\|
\nabla^2 \mathcal{G}_{\theta}
\left(
\mathbf{Y}_{\mathcal{S}_{aug}^{(k)}},\mathcal{S}_{aug}^{(k)},\mathcal{T}
\right)(\boldsymbol{x}_i,t_i)
-
\mu \varepsilon
\frac{
\partial^2 
\mathcal{G}_{\theta}
\left(
\mathbf{Y}_{\mathcal{S}_{aug}^{(k)}},\mathcal{S}_{aug}^{(k)},\mathcal{T}
\right)(\boldsymbol{x}_i,t_i)
}{
\partial t^2
}
\right\|_2^2,
\end{equation}

\begin{equation}
\lambda_b^{aug} \mathcal{L}^{aug}_b(\theta)
=
\frac{1}{N_bq}
\sum_{k=1}^{q}
\sum_{i=1}^{N_b}
\left\|
\mathcal{G}_{\theta}
\left(
\mathbf{Y}_{\mathcal{S}_{aug}^{(k)}},\mathcal{S}_{aug}^{(k)},\mathcal{T}
\right)(\boldsymbol{x}_i,t_i)
-
g(\boldsymbol{x}_i,t_i)
\right\|_2^2,
\end{equation}

\begin{equation} 
\label{eq:aug_m}
\lambda_d^{aug} \mathcal{L}^{aug}_d(\theta)
=
\frac{1}{qmn}
\sum_{k=1}^{q}
\sum_{i=1}^{m}
\sum_{j=1}^{n}
\left\|
\mathcal{G}_{\theta}
\left(
\mathbf{Y}_{\mathcal{S}_{aug}^{(k)}},\mathcal{S}_{aug}^{(k)},\mathcal{T}
\right)(\boldsymbol{x}_i,t_j)
-
E(\boldsymbol{x}_i,t_j)
\right\|_2^2,
\end{equation}
where $q$ is the number of sensor layouts $\mathcal{S}_{aug}$ generated for data augmentation,  $Y_{\mathcal{S}_{aug}}$ is the corresponding measurements, $\mathcal{G}_{\theta}\left(Y_{\mathcal{S}_{aug}^{(k)}},(\boldsymbol{x},t)\right)$ denotes the electric field estimation of the neural operator at $(\boldsymbol{x},t)$ with the $k$th sensor layout.
It is worth noting that in Eq. \eqref{eq:aug_m}, the points $(\boldsymbol{x}_i,t_j)$ for calculating $\mathcal{L}_d(\theta)$ are not the generated sensor points, but rather the sensor points in the dataset, which are the same as those used in Eq. \eqref{eq:data}.
Even under different layouts, this kind of physics-consistent data augmentation ensures consistency with measurements and also constraining the model to satisfy Eq. \eqref{eq:wave}.
\begin{algorithm}[H] 
\caption{General physics-informed training algorithm with physics-consistent data augmentation loss}
\label{alg:general_training}
\begin{algorithmic}[1]
\Input Training data $\mathcal{D}={\left\{\left(\mathbf{Y}_\mathcal{S}^{(i)},\mathcal{S}^{(i)},\mathcal{T}^{(i)}\right)\right\}_{i=1}^{N}}$; model $\mathcal{G}_{\theta}$, allowable sensor-location domain $\Omega_\mathcal{S}\subset\Omega$; learning rate $\alpha$; number of sensor-layouts generated in each batch $q$; number of collocation points $N_r$; number of boundary points $N_b$; numbers of epochs $P_1$ and $P_2$ for Stages 1 and 2;
\Statex
\Statex \textbf{Stage 1:  Physics-informed learning with a single layout of sensors data}
\While{ epoch $p \leq P_1$} 
    \State Compute model prediction $\hat{E}=\mathcal{G}_{\theta}\left(\mathbf{Y}_\mathcal{S},\mathcal{S},\mathcal{T}\right)(\boldsymbol{x},t)$ at the measurement points $(\boldsymbol{x},t)\in\mathcal{S}\times\mathcal{T}$ and calculate the measurement loss $\mathcal{L}_d(\theta)$;
    \State Randomly sample a mini-batch of collocation points $D_r$ uniformly from $\Omega \times [0,T]$ and compute the wave equation residual loss  $\mathcal{L}_{r}(\theta)$;
    \State Randomly sample a mini-batch of boundary points $D_b$ uniformly from $\partial\Omega \times [0,T]$ and compute the boundary condition loss $\mathcal{L}_{b}(\theta)$;
    \State Calculate physics-informed loss $\mathcal{L}_{PI}(\theta)=\lambda_r\mathcal{L}_{r}(\theta)+\lambda_b\mathcal{L}_{b}(\theta)+\lambda_d\mathcal{L}_{d}(\theta)$ as in \eqref{eq:loss};
    \State Update trainable parameters using Adam $\theta - \alpha \nabla_{\theta}\mathcal{L}_{PI} \rightarrow \theta $;
    \State $p \gets p + 1$
\EndWhile
\Statex
\Statex \textbf{Stage 2: Physics-consistent data augmentation learning}
\While{epoch~$p \leq P_2$} 
    \State Calculate physics-informed loss $\mathcal{L}_{PI}(\theta)$ as in Stage 1;
    \State Randomly generate sensor-layouts $\left\{\mathcal{S}_{aug}^{(k)}\right\}_{k=1}^{q} \subset \Omega_\mathcal{S}$ by uniformly sampling over $\Omega_\mathcal{S}$; 
    \State Compute model prediction $\hat{E}=\mathcal{G}_{\theta}\left(\mathbf{Y}_\mathcal{S},\mathcal{S},\mathcal{T}\right)(\boldsymbol{x},t)$ at pseudo-measurement points $(\boldsymbol{x},t)\in\mathcal{S}_{\mathrm{aug}}^{(k)}\times\mathcal{T}$ for $k=1,\dots,q$ to obtain pseudo-measurements $\mathbf{Y}_{\mathcal{S}_{aug}^{(k)}}$;
    \State Calculate the measurement-data augmentation loss $\mathcal{L}^{aug}_d(\theta)$;
    \State Uniformly sample a mini-batch of collocation points $D_r$ from $\Omega \times [0,T]$ and compute the augmented wave equation residual loss $\mathcal{L}_r^{aug}(\theta)$;
    \State Uniformly sample a mini-batch of boundary points $D_b$ from $\partial\Omega \times [0,T]$ and compute the augmented boundary condition loss $\mathcal{L}^{aug}_b(\theta)$;
    \State Compute loss function:
            \begin{equation*}
                \mathcal{L}_{total} = \mathcal{L}_{PI} + \mathcal{L}_{aug}
            \end{equation*}
    \State  Update trainable parameters using Adam $ \theta - \alpha \nabla_{\theta}\mathcal{L}_{total} \rightarrow \theta$;
    \State $p \gets p + 1$
\EndWhile
\State \Return $\theta$
\end{algorithmic}
\end{algorithm}


\section{Numerical results}\label{Res}
In this section, we present the numerical experiments and results of electric field reconstruction problems. 
We compare the SVPINO network structure with DeepONet \cite{lu2021learning}, NOMAD \cite{seidman2022nomad}, VIDON \cite{prasthofer2022variable}, and SetONet \cite{tretiakov2025setonet}, all of which can be directly integrated into the proposed physics-informed learning approach and the physics-consistent data augmentation learning method. 
The baseline models considered in this paper and their compatibility with different learning settings are presented in Table~\ref{tab:model_capabilities}.
Note that DeepONet and NOMAD can only be trained through physics-informed learning and can only reconstruct fields from a fixed sensor layout, while VIDON, SetONet, and SVPINO can be trained through both physics-informed learning and physics-consistent data augmentation and can handle varying sensor layouts. 
To evaluate the performance of these models, we verify the models in 1D and 2D examples based on the wave equation.
In addition, to verify the robustness of SVPINO to noise in the measurement data.
The overall training pipeline and the simulations are implemented in JAX. 

\begin{table}
\centering
\caption{Summary of the baseline model capabilities.}
\label{tab:model_capabilities}
\begin{tabular}{lccc}
\hline
Model & Sensor-layout flexibility & Physics-informed learning & Physics-consistent data augmentation learning \\
\hline
DeepONet & $\times$ & $\checkmark$ & $\times$ \\
NOMAD    & $\times$ & $\checkmark$ & $\times$ \\
VIDON    & $\checkmark$ & $\checkmark$ & $\checkmark$ \\
SetONet  & $\checkmark$ & $\checkmark$ & $\checkmark$ \\
SVPINO & $\checkmark$ & $\checkmark$ & $\checkmark$ \\
\hline
\end{tabular}
\end{table}

\subsection{Experimental setup}\label{}
\subsubsection{Datasets Generation}\label{}
The finite-difference time-domain method is used to simulate the electric field evolution, and the resulting numerical solutions are used as ground truth. To generate a physically reasonable dataset, the initial conditions are not randomly generated based on a certain probability distribution, but they are generated through a physically motivated excitation process. Specifically,  in $\left( \ref{Source}\right)$, Gaussian-modulated signals with various source locations $\boldsymbol{x}_s$  and amplitude $A$  are used to excite the evolution of the electric field. 
\begin{equation} \label{Source}
    C(\boldsymbol{x},t)=A
\exp\!\left(-\frac{(t-t_0)^2}{2w^2}\right)
\cos\!\left(2\pi f_c t+\phi\right)\delta(\boldsymbol{x}-\boldsymbol{x}_s)\,.
\end{equation}
Here, $\boldsymbol{x}_s$ denotes the source location, $A$ is the excitation amplitude, $t_0$ is the temporal center of the Gaussian envelope, $w$ controls the pulse width, $f_c$ denotes  the central frequency, which is set to $200$ $\mathrm{MHz}$, and $\phi$ is the initial phase.  In each case, $\boldsymbol{x}_s$ is randomly selected in space, and $A$ is randomly sampled from the interval $[0.5,\,1.5]$.
After the excitation process, the source term is set to $0$, and the subsequent source-free propagation of the electric field is used as the dataset. 
Note that the exact excitation signal is not included in the training data set. 

For the training dataset, we first divide the overall simulation data into a training set and a test set. Then, we randomly select the sensor layout to obtain sparse measurements. It should be noted that the sensor layout is fixed to obtain training data in all simulation cases. The test dataset consists of two parts:  test set with the same sensor layout as the training data and test set with unseen sensors layout. In this setup, the generalization performance of the model can be validated for new scenarios and sensor layouts.
In order to obtain more datasets with various initial conditions, we further divide each simulation dataset into fixed time windows. 

\subsubsection{Validation metrics}\label{}
The reconstruction accuracy of the models is validated using mean $l_2$ norm relative errors ($\mathrm{l_2RE\ } $), expressed as follows: (time space coupled)
\begin{equation}
  l_2\mathrm{RE\ }
= \frac{1}{n}\sum^{n}_{i=1}\frac{\|E(\boldsymbol{x},t) - E_{\theta}(\boldsymbol{x},t) \|_2}{\|E(\boldsymbol{x},t)\|_2},
\end{equation}
where $E(\boldsymbol{x},t) $ denotes the ground truth and $E_{\theta}(\boldsymbol{x},t)$ denotes the output of the neural operator, respectively, while 
$n$ denotes the number of tested time windows.
The root mean square Error ($\mathrm{RMSE}$) is also used as an auxiliary validation metric. 

\subsection{1D wave equations}\label{}
The 1D wave equations for the electric field are defined as follows:
\begin{equation}
\begin{cases}
\dfrac{\partial^2 E(x,t)}{\partial x^2}
-
\mu\varepsilon
\dfrac{\partial^2 E(x,t)}{\partial t^2}
=0,
& x\in(0,L),\ t\in(0,T], \\[6pt]

E(0,t)=0,\quad E(L,t)=0,
& t\in(0,T], \\[6pt]

E(x,0)=E_0(x),
\end{cases}
\label{eq:1d_wave_pec_unknown_ic}
\end{equation}
where $L=32\,\mathrm{m}$, $T= 6\,\mathrm{ns}$, and the boundary condition leads to a full reflection of the electric field waves
at both boundaries of the domain. For simplicity, permittivity $\varepsilon$ and permeability $\mu$ are set to unity. Therefore, the
wave speed is $c=1/\sqrt{\mu\varepsilon}=1 \, \mathrm{m}/\mathrm{ns}$.
The ground truth of the electric field is obtained using the finite-difference time-domain method on a 128 grid with a spatial step of $\Delta x = 0.25\,\mathrm{m}$ and a time step of $\Delta t = 0.1\,\mathrm{ns}$.
The training dataset contains 10000 time windows from 200 independent simulations, with 50 time windows in each simulation.
The duration of each time window is $6~\mathrm{ns}$ and the sampling time step is $0.6~\mathrm{ns}$.
The hyperparameters and training configurations of the models are summarized in Appendix \ref{app:implementation} to ensure an equitable comparison of all methods and to facilitate reproducibility. All models are trained through Adam with a learning rate $\alpha = 3 \cdot 10^{-4}$.
The $l_2\mathrm{RE\ }$ and $\mathrm{RMSE}$ are evaluated on a $128$ spatial grid with $61$ temporal snapshots.

\begin{figure}[pos=H]
	\centering
	\includegraphics[width=0.95\textwidth]{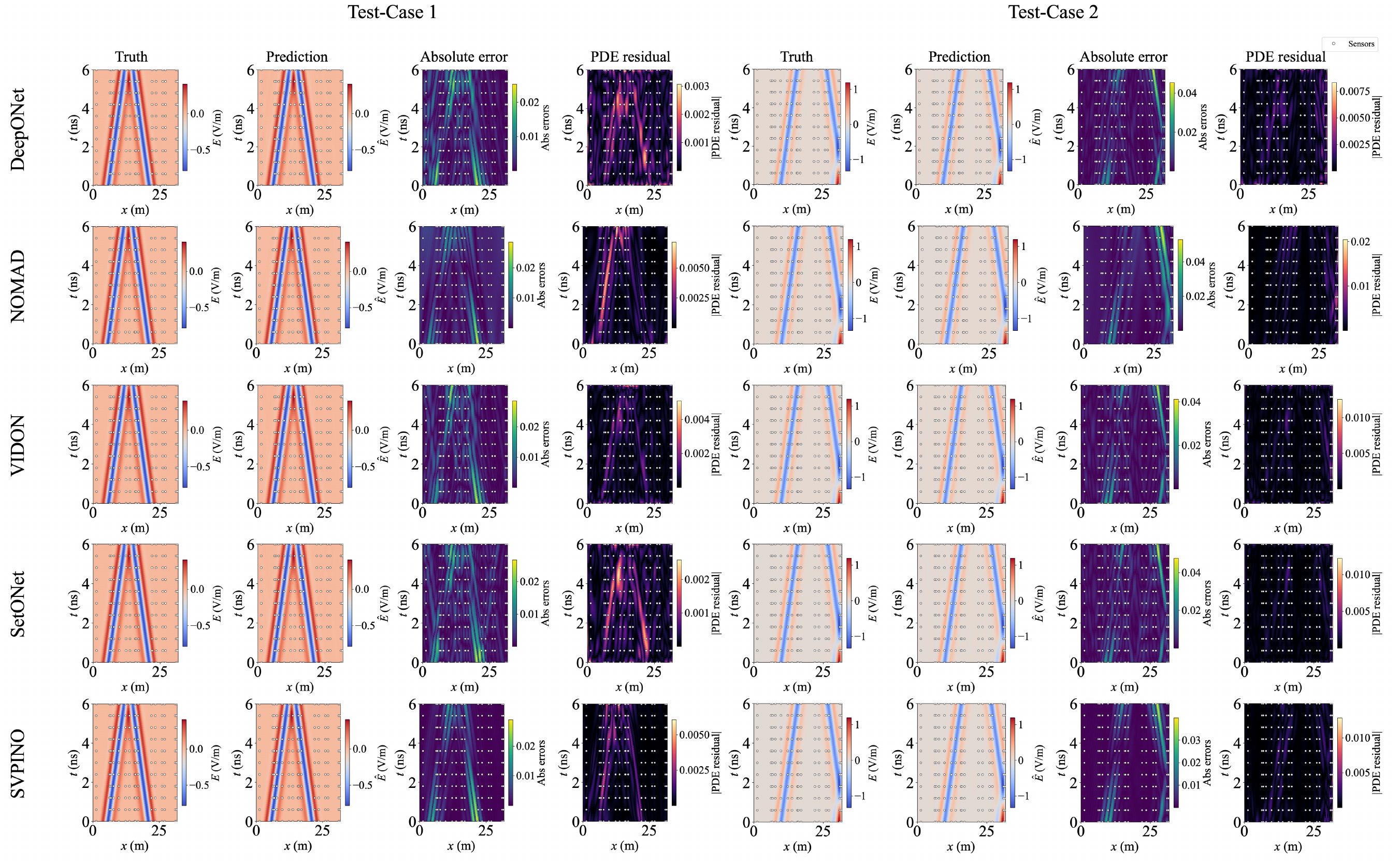}
	\caption{The reconstruction performance of the proposed SVPINO trained via the proposed physics-informed learning pipeline.}
	\label{fig:1DFIXmap}
\end{figure}

\begin{figure}[pos=!htbp]
	\centering
	\includegraphics[width=0.85\textwidth]{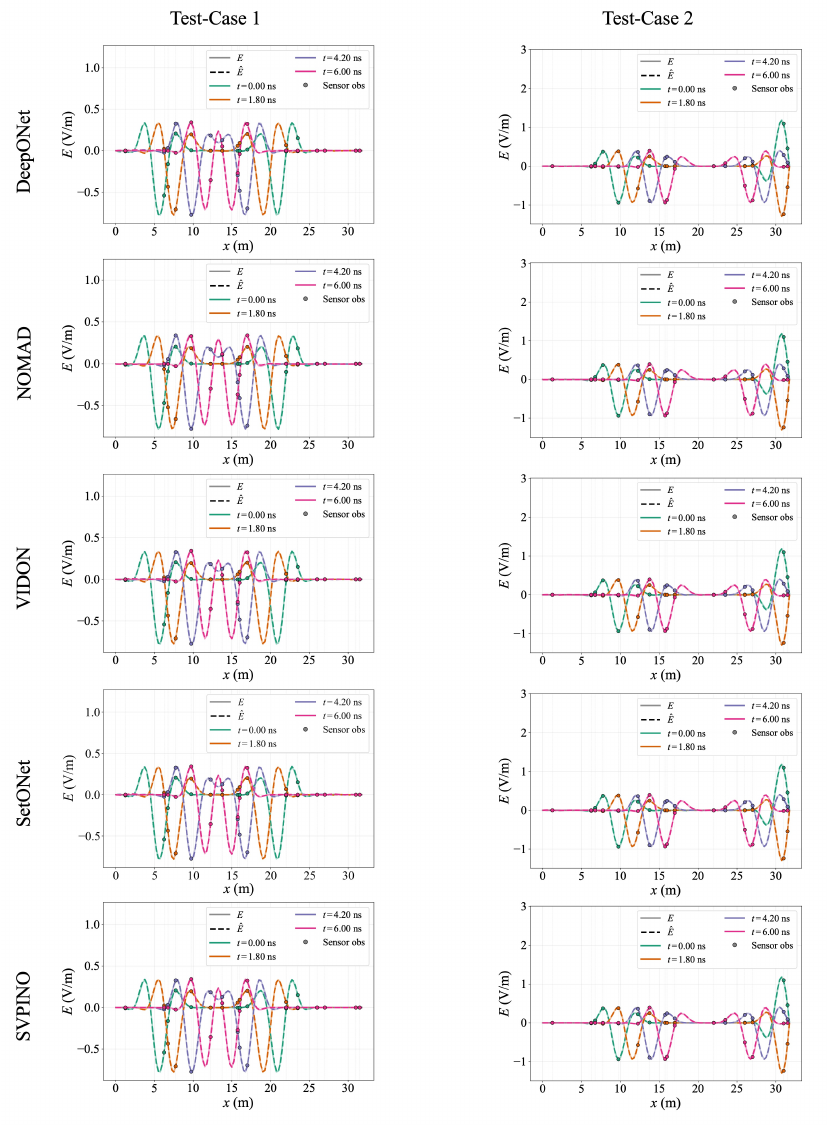}
	\caption{The reconstruction performance of trained models with fixed sensor layout using the proposed physics-informed learning pipeline.}
	\label{fig:1DFIX}
\end{figure}

We first investigate the performance of the models that only trained with physics-informed learning.
Training data is obtained from $16$ uniformly distributed sensors.
Fig. \ref{fig:1DFIX} shows the reconstructed field from the output of  the models based on the same sensor layout as the training dataset.
The interpolation results between sampling times, along with the corresponding absolute error and PDE residuals, are presented in Fig. \ref{fig:1DFIXmap}.
Table \ref{tab:quantitative_comparison_1d} shows the overall performance of the proposed SVPINO and the compared models, all of which are trained only with physics-informed learning and evaluated in the $1000$ test windows with the same sensor layout as in the training data.
The number of trainable parameters for each model is also presented in Table \ref{tab:quantitative_comparison_1d}.
Our proposed SVPINO model achieves the lowest $l_2\mathrm{RE\ }$ and $\mathrm{RMSE}$ in the cases with a fixed sensor layout. This demonstrates the effectiveness of SVPINO and its generalization capability to new measurement values.
\vspace{-6mm}
\begin{table}[pos=H]
\centering
\caption{Reconstruction performance  of different models trained with physics-informed learning pipeline and tested on the test sets under the same fixed sensor layout.}
\label{tab:quantitative_comparison_1d}

\begin{tabular}{lccccccc}
\toprule
\multirow{1}{*}{Method} & \multirow{1}{*}{Parameters $(\mathrm{M})$} 
& \multicolumn{1}{c}{$l_2\mathrm{RE\ }$} 
& \multicolumn{1}{c}{$\mathrm{RMSE}$} \\
\midrule
DeepONet & $0.276$ &  $ 2.509\cdot 10^{-2}  $      & $ 9.591\cdot10^{-3}  $   \\
NOMAD    & $0.210$ & $ 2.230\cdot10^{-2}$          & $ 8.300\cdot10^{-3}$  \\
VIDON    & $0.546$ & $2.589\cdot10^{-2}$           & $ 9.867\cdot10^{-3}$  \\
SetONet  & $0.322$   &  $ 2.449\cdot 10^{-2} $     & $ 9.355\cdot10^{-3} $   \\
SVPINO   & $0.609$ & $\mathbf{1.899\cdot10^{-2}}$  & $ \mathbf{7.259\cdot10^{-3}} $ \\
\bottomrule
\end{tabular}
\end{table}
\vspace{-6mm}
\begin{figure}[pos=H]
	\centering
	\includegraphics[width=0.8\textwidth]{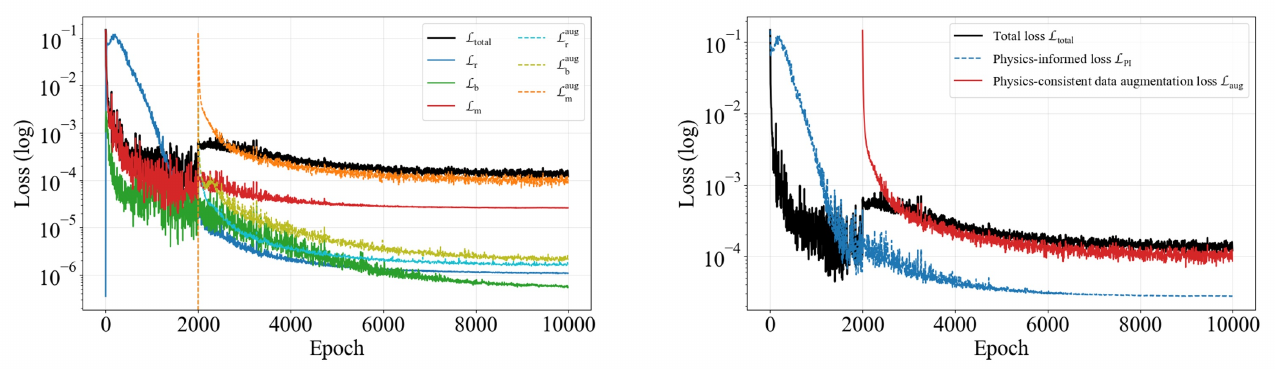}
	\caption{Physics informed loss and physics-consistent data augmentation loss of SVPINO during the training process.}
	\label{fig:1Dloss}
\end{figure}
\vspace{-6mm}

\begin{figure}[pos=H]
	\centering
	\includegraphics[width=\textwidth]{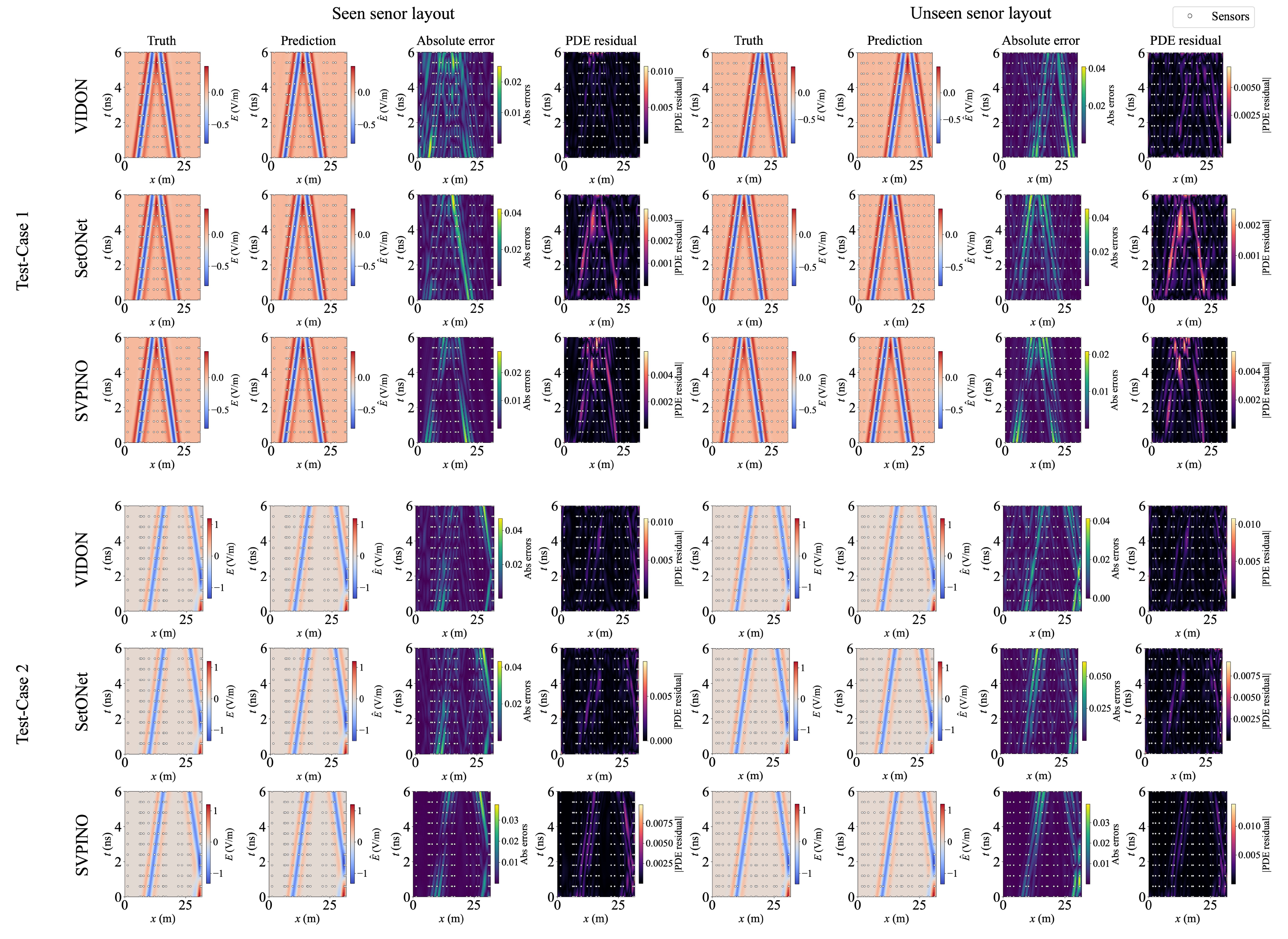}
	\caption{Reconstruction performance of the models trained with physics-informed learning  pipeline including physics-consistent data augmentation.}
	\label{fig:1DVarymap}
\end{figure}

\begin{figure}[pos=H]
	\centering
	\includegraphics[width=\textwidth]{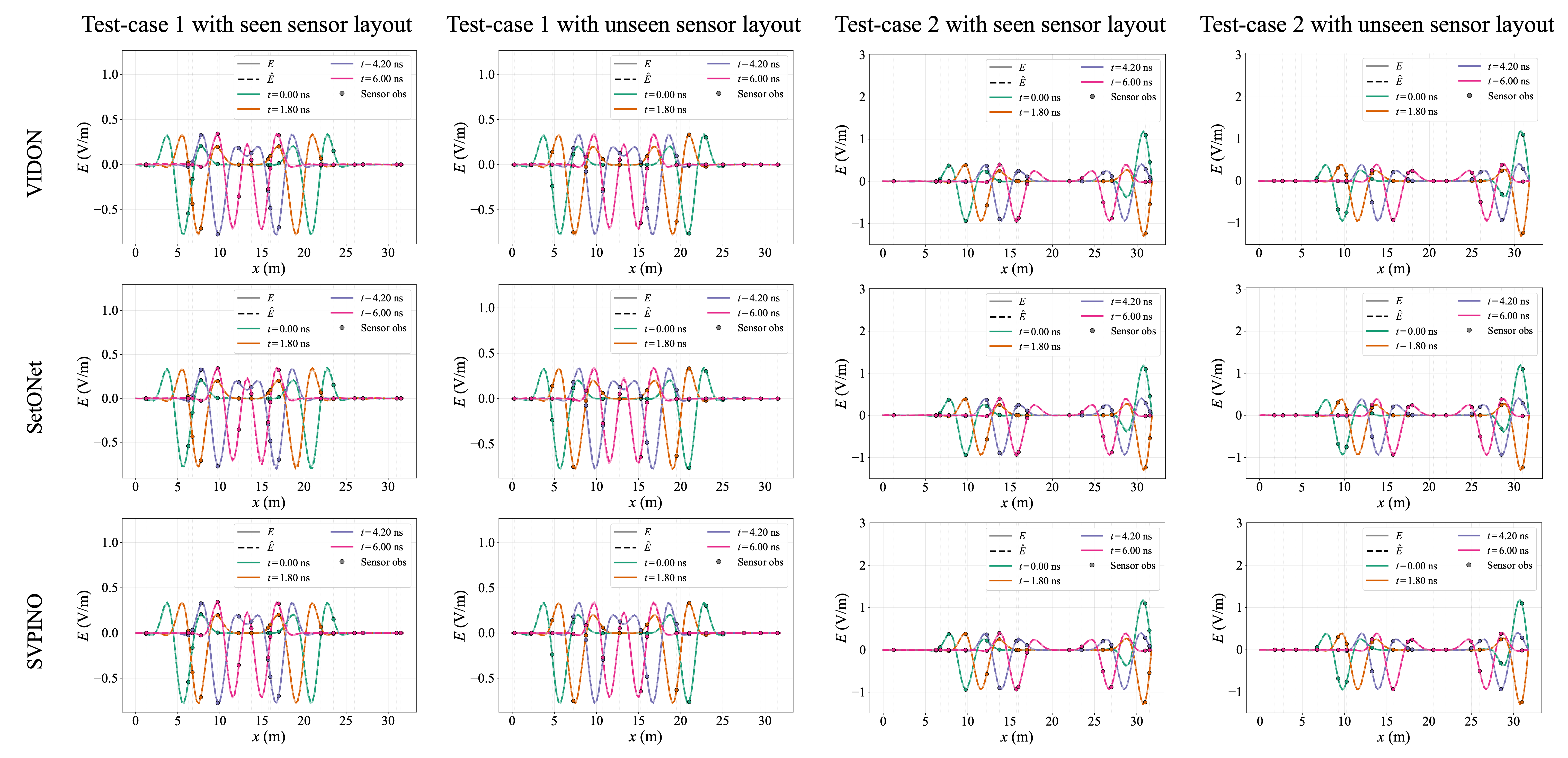}
	\caption{The reconstruction performance of models with  varying sensor layout  trained with the physics informed learning pipeline including physics-consistent data augmentation.}
	\label{fig:1DVary}
\end{figure}

Next, the baseline models and SVPINO are trained with physics-informed learning and physics-consistent data augmentation learning.
Fig. \ref{fig:1Dloss} shows the loss curves of SVPINO during the training process.
In Fig. \ref{fig:1DVarymap} and \ref{fig:1DVary}, the comparison of the reconstructed solution between SVPINO and the baseline models in different sensor layout cases. 
The models are evaluated in $1000$ test window samples with the same sensor layout cases, $1000$ training window samples with varying sensor layout cases, and $1000$ test window samples with varying sensor layout cases. 
These results indicate that physics-consistent data augmentation learning can make models generalize to different sensor layouts, even though we only have data with a single sensor  layout.
The reconstruction accuracy of the models is presented in Table \ref{tab:quantitative_comparison_1d_VV}.
These results indicate the better generalization performance of our proposed SVPINO against the baseline models on both new measurements and new sensor layouts.
We can also observe that the physics-consistent data augmentation learning can improve the accuracy of all models on the same sensor layout.
\vspace{-4mm}

\vspace{-4mm}
\begin{figure}[pos= H]
	\centering
	\includegraphics[width=\textwidth]{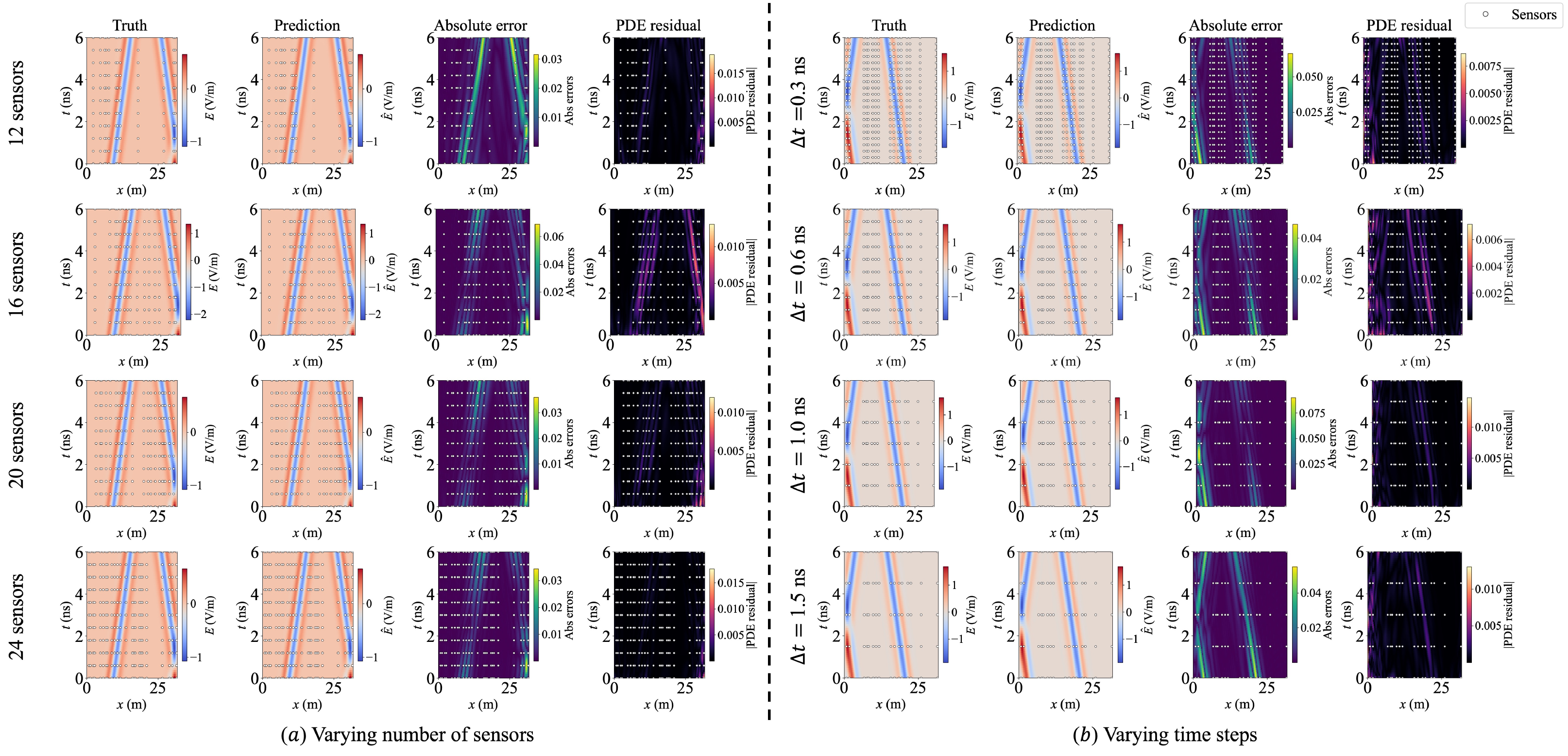}
	\caption{Reconstruction accuracy of SVPINO under varying number of sensors and times steps. $(a)$ Performance under different numbers of sensors with a time step of $0.6~\mathrm{ns}$.\;$(b)$ Performance across different time steps using $16$ sensors. }
	\label{fig:1DVaryST}
\end{figure}

\vspace{-8mm}
\begin{table}[pos=H]
\centering
\caption{ Reconstruction performance  of different models trained with physics-informed learning using physics-consistent data augmentation and tested on the test sets.}
\label{tab:quantitative_comparison_1d_VV}
\resizebox{0.625\columnwidth}{!}{%
\begin{tabular}{lcccc}
\toprule
\multirow{2}{*}{Method} 
& \multicolumn{2}{c}{\makecell{Test set with\\same sensor layout}}

& \multicolumn{2}{c}{\makecell{Test set with\\varying sensor layout}} \\
\cmidrule(lr){2-3} \cmidrule(lr){4-5} \
&$l_2\mathrm{RE\ }$ & $\mathrm{RMSE\ }$ &$l_2\mathrm{RE\ }$ & $\mathrm{RMSE\ }$   \\
\midrule
VIDON    & $3.222\cdot10^{-2} $ & $1.218\cdot10^{-2}$ & $5.325\cdot10^{-2}$ & $1.894\cdot10^{-2}$\\
SetONet  & $3.211\cdot10^{-2}$ & $1.201\cdot10^{-2}$ & $3.614\cdot10^{-2}$ & $1.339\cdot10^{-2}$\\
SVPINO   & $\mathbf{1.871\cdot10^{-2}}$ & $\mathbf{7.132\cdot10^{-3}}$ &$\mathbf{2.025\cdot10^{-2}}$&  $\mathbf{7.744\cdot10^{-3}}$\\
\bottomrule
\end{tabular}
}
\end{table}
\begin{figure}[pos= !htbp]
	\centering
	\includegraphics[width=0.55\textwidth]{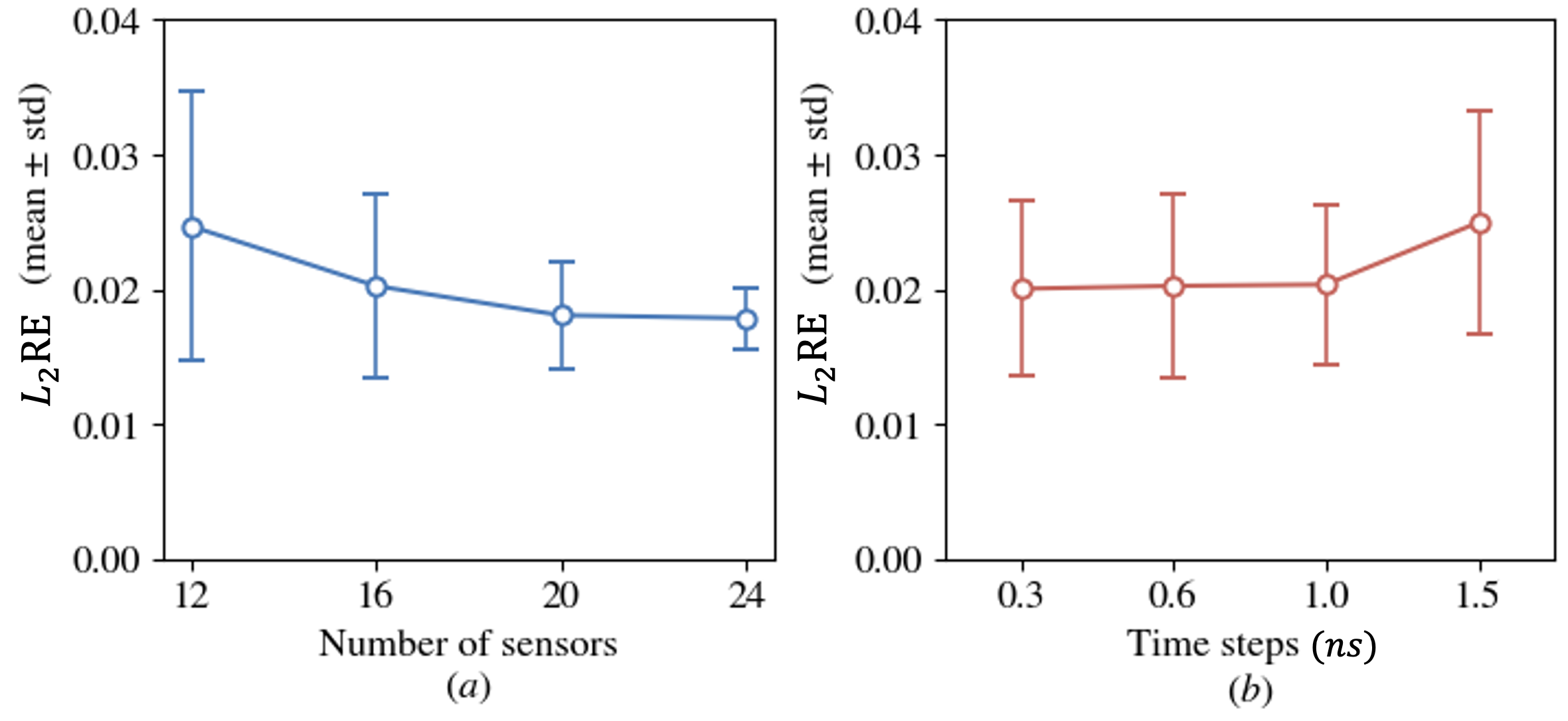}
	\caption{Reconstruction accuracy of SVPINO under varying number of sensors and times steps. $(a)$ Performance under different numbers of sensors with a time step of $0.6~\mathrm{ns}$.\;$(b)$ Performance across different time steps using $16$ sensors. }
	\label{fig:1DVarytrend}
\end{figure}
We further investigated the impact of sensor availability and sampling step size on the reconstruction performance, training the model with data from different numbers of sensors and sampling time steps. The corresponding results are presented in Fig. ~\ref{fig:1DVarytrend} and \ref{fig:1DVaryST}.
The reconstruction performance of SVPINO remains stable when the number of sensors ranges from $12$ to $24$ and the sampling time vary from $0.3~\mathrm{ns}$ to $1.5~\mathrm{ns}$.
As the number of sensors in the training data increased, the $l_2\mathrm{RE}$ of SVPINO  decreased from $2.468\cdot 10^{-2}\pm 1.002\cdot 10^{-2}$ to $1.785\cdot 10^{-2} \pm 2.313\cdot 10^{-3}$.
However, when the number of sensors is reduced to $8$, the $l_2\mathrm{RE\ }$ increases to $4.591\cdot 10^{-2}$ with a standard deviation of $9.854\cdot 10^{-2}$, indicating that the generalization performance and stability of the model decrease. This may be due to insufficient information from the sparse measurements, as some sensor layouts may not be able to fully capture the features of the field dynamics within the considered time window.
\vspace{-4mm}

\subsubsection{Ablation study}\label{}
In order to investigate contributions of different components of the proposed model, such as temporal and layout attention blocks, Fourier feature based position embedding, and nonlinear decoder, seven configurations of the model structure are evaluated : $(1)$ SVPINO without attention blocks, $(2)$ SVPINO with temporal attention block,  $(3)$ SVPINO with layout attention block, $(4)$ SVPINO with layout and temporal attention blocks, $(5)$ SVPINO with global attention block,  $(6)$ SVPINO without Fourier embedding, and $(7)$ SVPINO without query encoding . Note that the difference between $(4)$ and SVPINO lies in the order of the attention blocks, and the global attention module applies attention along both the sensor and temporal dimensions.
The results of models with different configuration  are presented in Table \ref{tab:ablation_comparison_1d}.

\begin{table}[pos=!htbp]
\centering
\caption{Ablation study of SVPINO. The comparison of SVPINO with different structures.}
\label{tab:ablation_comparison_1d}

\resizebox{0.85\columnwidth}{!}{%
\begin{tabular}{lcccccc}
\toprule
\multirow{2}{*}{Method} & \multirow{2}{*}{Parameters $(\mathrm{M})$} 
& \multicolumn{2}{c}{\makecell{Test set with\\same sensor layout}}
& \multicolumn{2}{c}{\makecell{Test set with\\varying sensor layout}} \\
\cmidrule(lr){3-4} \cmidrule(lr){5-6}\
&& $l_2\mathrm{RE}$  & $\mathrm{RMSE\ }$ & $l_2\mathrm{RE}$  & $\mathrm{RMSE\ }$  \\
\midrule
Without attention &$0.345$ & $1.916\cdot10^{-2} $ & $7.286\cdot10^{-3}$ & $2.502\cdot10^{-2}$ & $9.532\cdot10^{-3}$\\
Only temporal attention &$0.477$ & $1.877\cdot10^{-2}$ & $7.171\cdot10^{-3}$ & $2.076\cdot10^{-2}$ & $8.234\cdot10^{-3}$ \\
Only layout attention &$0.477$ & $1.894\cdot10^{-2}$ & $7.227\cdot10^{-3}$ & $2.194\cdot10^{-2}$ & $8.379\cdot10^{-3}$ \\
Layout \& temporal attention &$0.609$ & $2.114\cdot10^{-2}$ & $8.046\cdot10^{-3}$ & $2.364\cdot10^{-2}$ & $9.078\cdot10^{-3}$ \\
Global attention &$0.477$ & $1.867\cdot10^{-2}$ & $7.122\cdot10^{-3}$ & $2.126\cdot10^{-2}$ & $8.088\cdot10^{-2}$ \\
Without Fourier embedding &$0.608$ & $1.904\cdot10^{-2}$ & $7.243\cdot10^{-2}$ & $2.227\cdot10^{-2}$ & $8.436\cdot10^{-3}$ \\
Without query encoding   &$0.559$ & $1.931\cdot10^{-2}$ & $7.335\cdot10^{-2}$ & $2.039\cdot10^{-2}$ & $6.827\cdot10^{-3}$ \\
SVPINO &$0.609$  & $1.871\cdot10^{-2}$ & $7.132\cdot10^{-3}$  &$2.025\cdot10^{-2}$&  $7.744\cdot10^{-3}$\\
\bottomrule
\end{tabular}
}
\end{table}
The results show that applying attention blocks can improve the generalization performance of the model when dealing with varying sensor layouts. In addition, the comparison between SVPINO and $(3)$ shows that the time-first, layout-later attention mechanism achieves better results.
The comparison with $(6)$ reveals that Fourier feature based position embedding leads to better generalization.

\FloatBarrier
\subsection{2D wave equations}\label{}
The 2D wave equations for the electric field are defined as follows:
\begin{equation}
\begin{cases}
\dfrac{\partial^2 E(x,y,t)}{\partial x^2}
+
\dfrac{\partial^2 E(x,y,t)}{\partial y^2}
-
\mu\varepsilon
\dfrac{\partial^2 E(x,y,t)}{\partial t^2}
=0,
& x\in(0,L_x),\ y\in(0,L_y),\ t\in(0,T], \\[8pt]

E(0,y,t)=0,\quad E(L_x,y,t)=0,
& y\in(0,L_y),\ t\in(0,T], \\[6pt]

E(x,0,t)=0,\quad E(x,L_y,t)=0,
& x\in(0,L_x),\ t\in(0,T], \\[6pt]

E(x,y,0)=E_0(x,y),
& x\in(0,L_x),\ y\in(0,L_y),
\end{cases}
\label{eq:2d_wave_pec_unknown_ic}
\end{equation}
where $L_x=L_y=15.875\,\mathrm{m}$, $T= 6\,\mathrm{ns}$, and the electric field waves are reflected at all boundaries of the domain. 
The permittivity $\varepsilon$ and the permeability $\mu$ are set to unity. Therefore, the
wave speed is $c=1/\sqrt{\mu\varepsilon}=1 \, \mathrm{m}/\mathrm{ns}$.
The ground truth of the electric field is obtained using the finite-difference time-domain method on a $128\times 128$ grid with a spatial step of $\Delta x = 0.125\,\mathrm{m}$ and a time step of $\Delta t = 0.05\,\mathrm{ns}$.
The training dataset contains $26000$ time windows from $520$ simulations. 
The duration of each time window is $ 6 $ ns and the sampling time step is $1.0$ ns.
The hyperparameters and training configurations of the models for 2D cases are summarized in Table \ref{tab:hyperparameters2d}.
The $l_2\mathrm{RE\ }$ and $\mathrm{RMSE}$ are evaluated on a $128\times 128$ spatial grid with $121$ temporal snapshots.
The time interval between snapshots is $\Delta t = 0.05\,\mathrm{ns}$.

\begin{table}[pos=!htbp]
\centering
\caption{Reconstruction performance of models trained with the physics-informed learning pipeline and tested  on the test sets under the fixed sensor layout.}
\label{tab:quantitative_comparison_2d}

\begin{tabular}{lccccccc}
\toprule
\multirow{1}{*}{Method} & \multirow{1}{*}{Parameters $(\mathrm{M})$} 
& \multicolumn{1}{c}{$l_2\mathrm{RE}$} 
& \multicolumn{1}{c}{$\mathrm{RMSE\ }$} \\
\midrule
DeepONet & $1.144 $& $2.002\cdot10^{-2}$ &$3.016\cdot10^{-4}$\\        
NOMAD    & $0.863$ & $1.038\cdot10^{-2}$ &$1.549\cdot10^{-4}$\\
VIDON    & $1.680$ & $1.976\cdot10^{-2}$ &$2.989\cdot10^{-4}$\\
SetONet  & $0.925$ & $2.209\cdot10^{-2}$ &$3.335\cdot10^{-4}$\\
SVPINO   & $1.449$ & $\mathbf{6.921\cdot10^{-3}}$ & $\mathbf{1.062\cdot10^{-4}} $ \\
\bottomrule
\end{tabular}
\end{table}

\begin{figure}[pos=!htbp]
	\centering
	\includegraphics[width=0.9\textwidth]{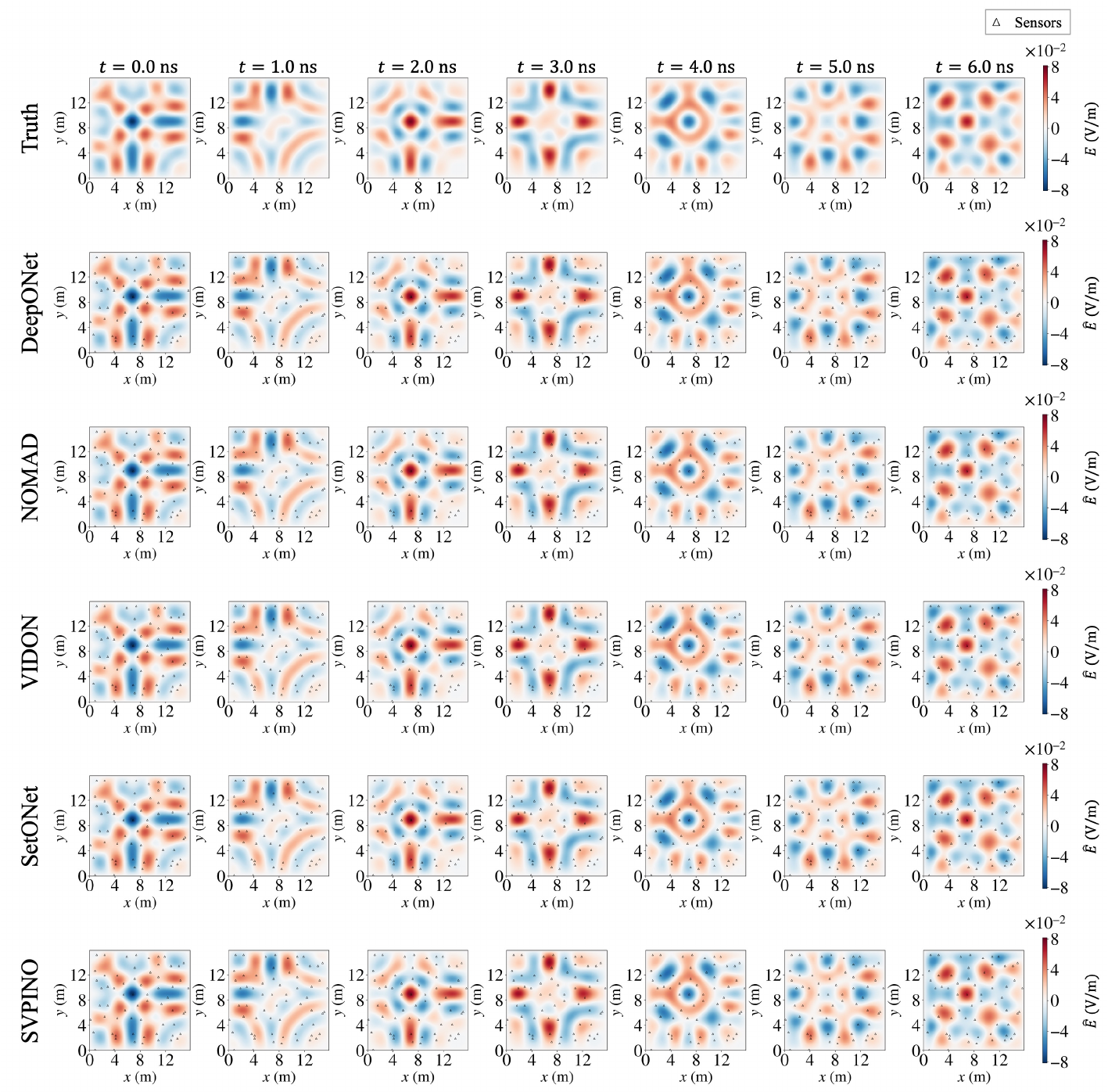}
	\caption{Reconstruction results of models trained with physics-informed learning pipeline under fixed sensors layout.}
	\label{fig:2dFix}
\end{figure}

\begin{figure}[pos=!htbp]
    \vspace{-0.25cm}
	\centering
	\includegraphics[width=0.8\textwidth]{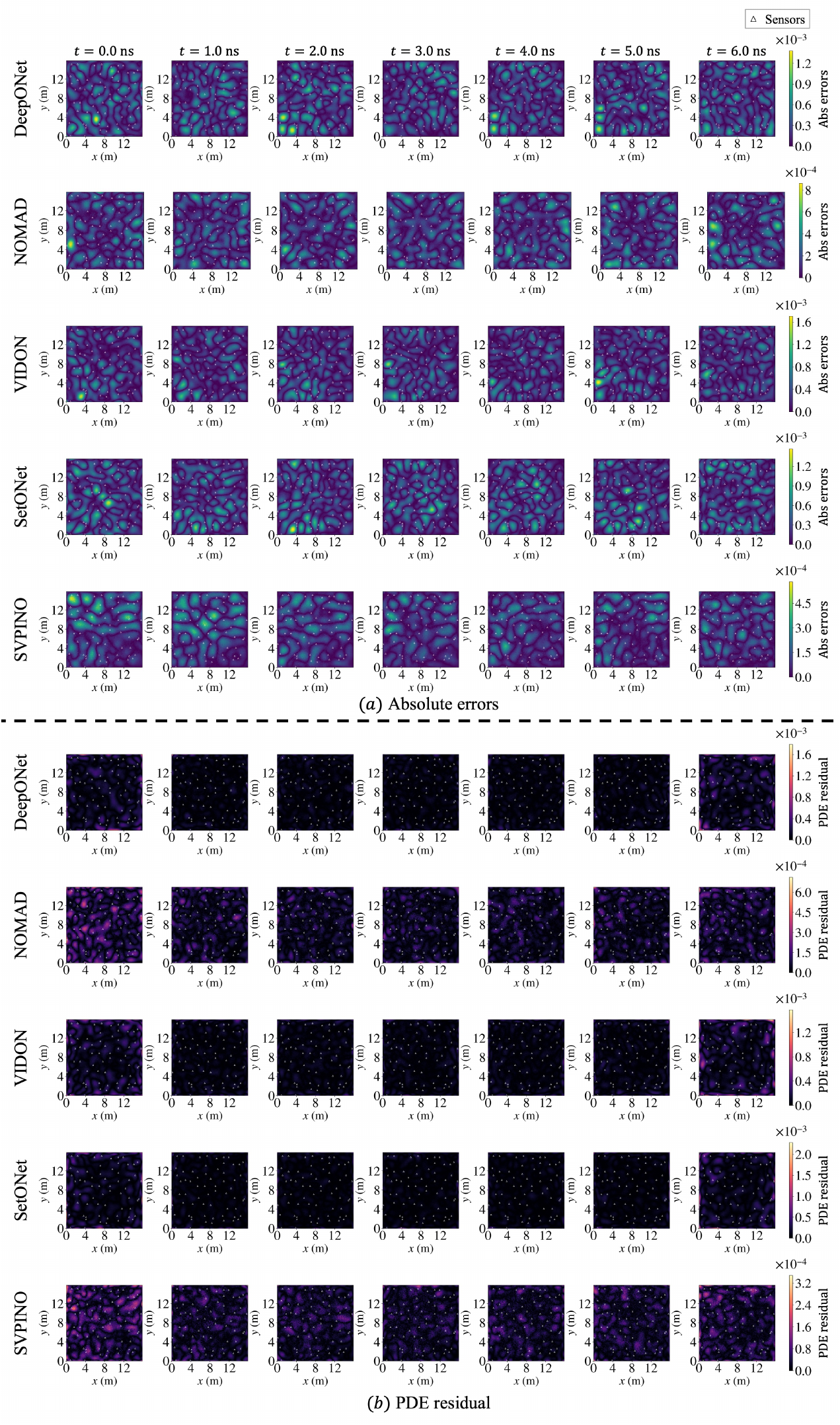}
    \vspace{-0.25cm}
	\caption{Reconstruction errors of models trained with the physics-informed learning pipeline under fixed sensors layout.}
	\label{fig:2dFixerror}
\end{figure}

First, the performance of models trained with physics-informed learning is investigated. Training data is obtained by $64$ sensors whose locations are uniformly distributed. The field reconstruction based on the output of the  models in a test case is presented in Fig. \ref{fig:2dFix} and \ref{fig:2dFixerror}. 
The SVPINO has lower absolute errors and PDE residuals than the baseline models.
The $l_2\mathrm{RE\ }$ and $\mathrm{RMSE\ }$ of the models are summarized in Table \ref{tab:quantitative_comparison_2d_VV}, which are evaluated in the $2000$ test time windows.
The results show that SVPINO achieves better reconstruction performance compared to baseline models when trained with physics-informed learning.
Among the baseline models, the NOMAD with nonlinear decoders achieves the lowest reconstruction errors.


\begin{figure}[pos=!htbp]
	\centering
	\includegraphics[width=0.9\textwidth]{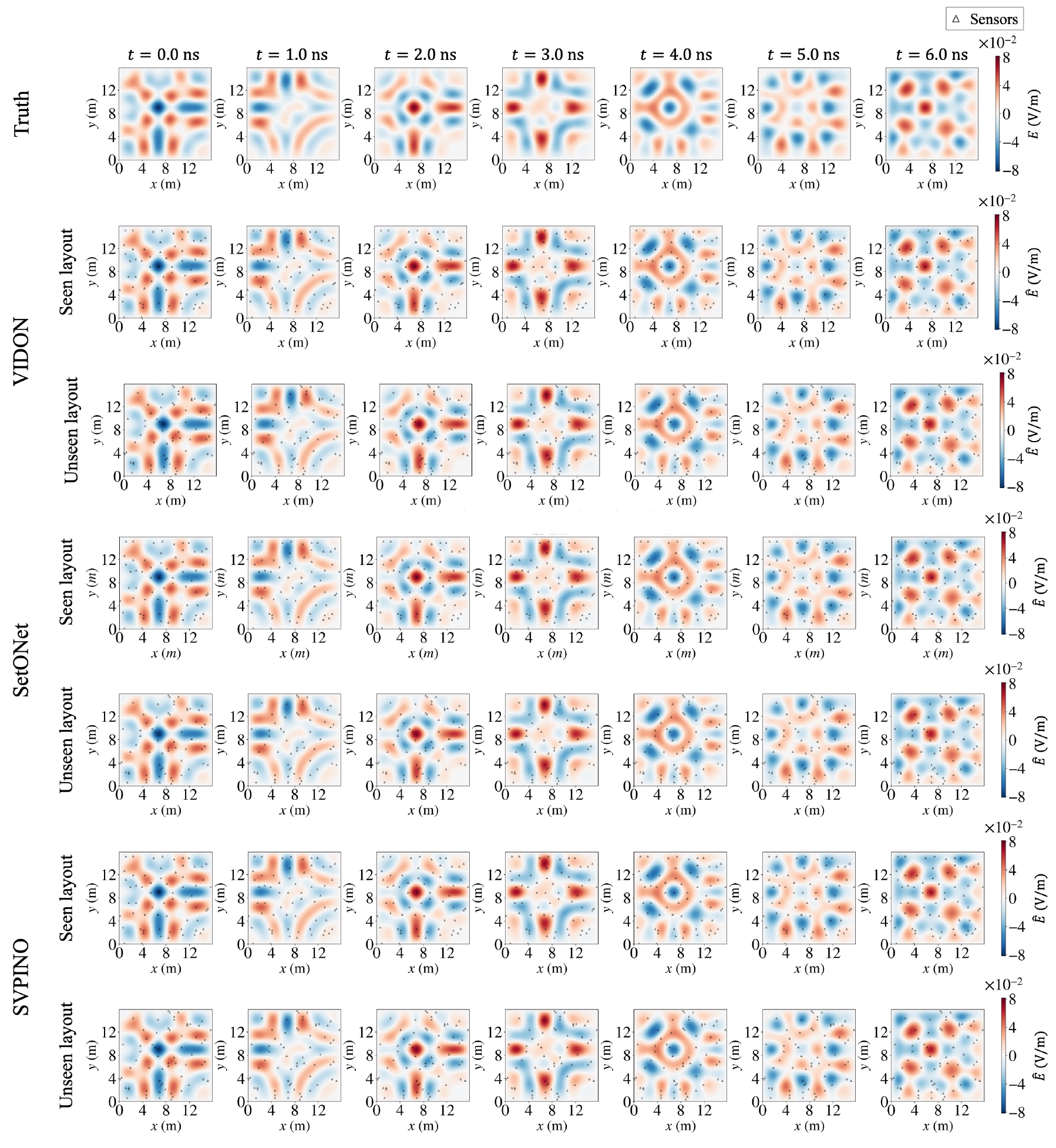}
	\caption{Reconstruction results of models trained with the physics-informed learning pipeline with physics-consistent data augmentation under seen and unseen sensors layouts.}
	\label{fig:2dvary}
\end{figure}

\begin{figure}[pos=!htbp]
	\centering
    \vspace{-0.25cm}
	\includegraphics[width=0.7\textwidth]{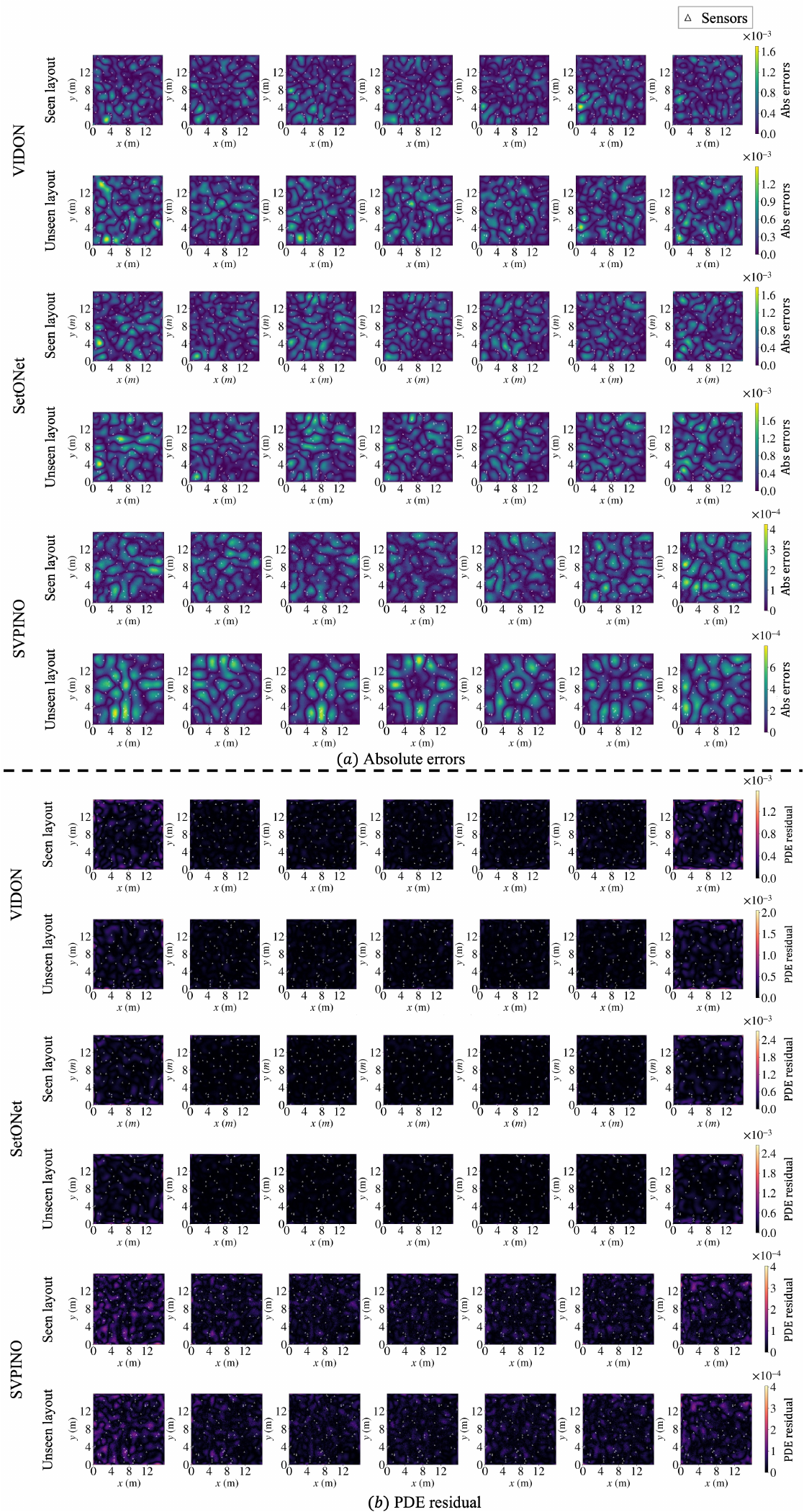}
    \vspace{-0.125cm}
	\caption{Absolute errors and PDE residuals of models trained with physics-informed learning pipeline using physics-consistent data augmentation under seen and unseen sensors layouts.}
	\label{fig:2dabsvary}
\end{figure}

\begin{figure}[pos=!htbp]
	\centering
    \includegraphics[width=0.75\textwidth]{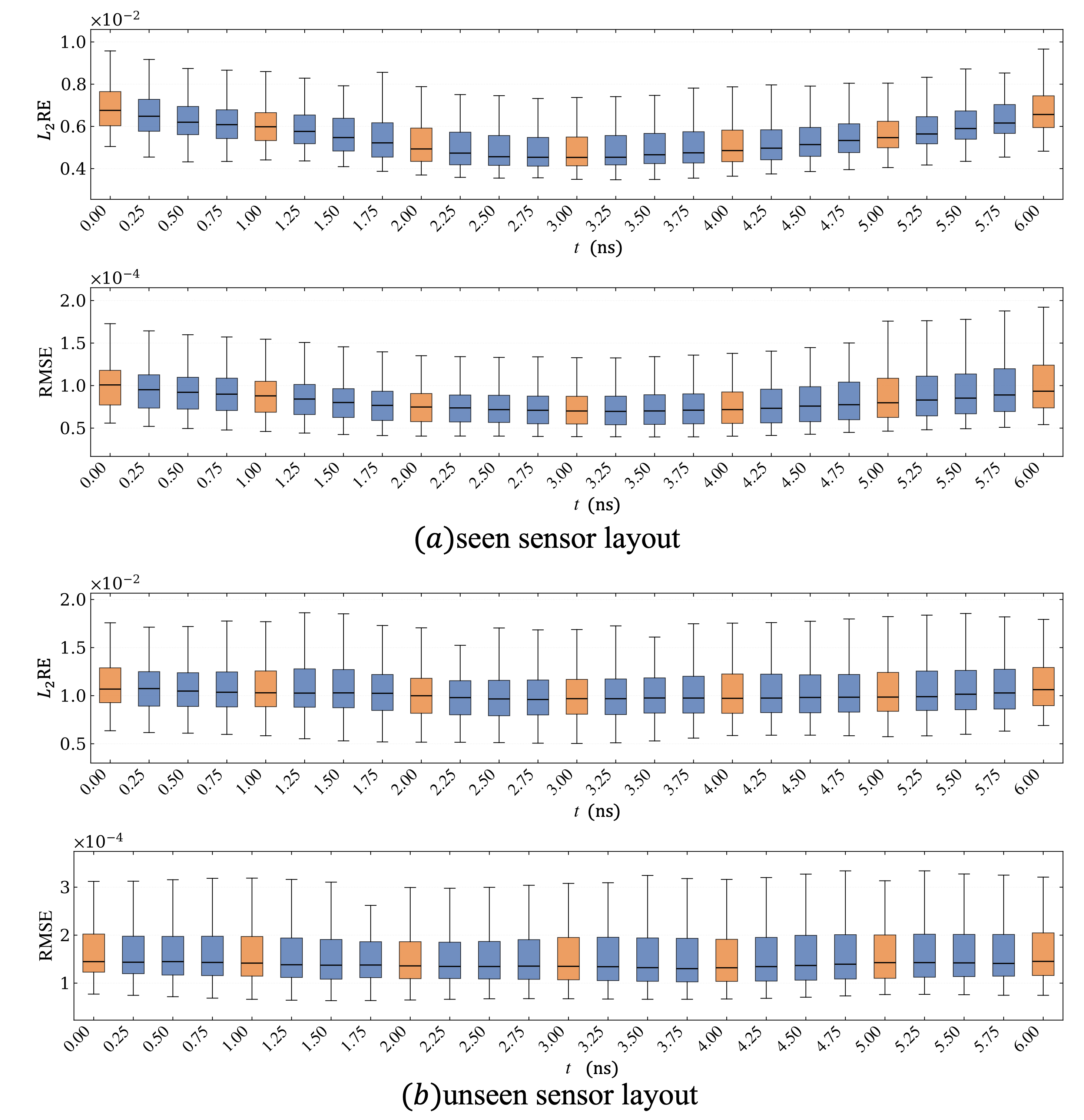}
	\caption{Temporal evolution of SVPINO reconstruction errors under seen and unseen sensor layouts.}
	\label{fig:2dinter}
\end{figure}

The baseline models and SVPINO are then trained with physics-informed learning and physics-consistent data augmentation learning. Fig. \ref{fig:2dvary} presents the reconstruction results of the models in the same test time window as in Fig. \ref{fig:2dFix} with seen and unseen sensor layouts.
The corresponding absolute errors and PDE residuals are shown in Fig.\ref{fig:2dabsvary}.
The SVPINO shows the lowest absolute errors and PDE residuals, even in the case of unseen layouts. Table. \ref{tab:quantitative_comparison_2d_VV} reports on the $l_2\mathrm{RE}$ and $\mathrm{RMSE}$ of the models in the test sets. The results show that SVPINO can achieve more accurate reconstruction results than the baseline models. The physics-consistent data augmentation decreases the reconstruction accuracy of SVPINO with seen sensor layout from $6.921\cdot10^{-3}$ to $5.758\cdot10^{-3}$.
This demonstrates that learning  with  physics-consistent data augmentation learning that not only enables SVPINO to generalize to unseen sensor layouts, but also improves the reconstruction accuracy of SVPINO under seen sensor layouts.
Fig. \ref{fig:2dinter} illustrates the reconstruction performance of SVPINO at sampled and unsampled time instances. Under both seen and unseen sensor layouts, SVPINO exhibits stable reconstruction results at both sampled time instances and intermediate time instants, which demonstrates stable temporal interpolation performance.

\begin{table}[pos=!htbp]
\centering
\caption{Reconstruction results  of different models trained with physics-informed learning using physics-consistent data augmentation and compared on the test sets.}
\label{tab:quantitative_comparison_2d_VV}
\resizebox{0.6\columnwidth}{!}{%
\begin{tabular}{lcccc}
\toprule
\multirow{2}{*}{Method} 
& \multicolumn{2}{c}{\makecell{Test set with\\same sensor layout}}
& \multicolumn{2}{c}{\makecell{Test set with\\varying sensor layout}} \\
\cmidrule(lr){2-3} \cmidrule(lr){4-5} \
&$l_2\mathrm{RE}$ & $\mathrm{RMSE\ }$ &$L_2$ RE & $\mathrm{RMSE\ }$  \\
\midrule
VIDON    & $2.178 \cdot10^{-2} $ & $3.295 \cdot10^{-4}$ &   $3.122 \cdot10^{-2}$ &$4.685\cdot10^{-4}$\\
SetONet  & $2.466\cdot10^{-2}$ & $3.754\cdot10^{-4}$ &   $3.263\cdot10^{-2}$ & $4.896\cdot10^{-4}$\\
SVPINO   & $\mathbf{5.758\cdot10^{-3}}$ & $\mathbf{8.830\cdot10^{-4}}$  & $\mathbf{1.103\cdot10^{-2}}$ & $\mathbf{1.685\cdot10^{-4}}$\\
\bottomrule
\end{tabular}
}
\end{table}
\FloatBarrier

\subsubsection{Robustness analysis against  measurement noise}\label{}

In this subsection, we first investigate the robustness of SVPINO with noisy measurements.
We assume that the measurement noise follows an independent Gaussian distribution.
Gaussian noise $\eta_i$ is added to the sparse test measurements $E_i$ for $i=1,...,N_m$ as follows.
\begin{equation}\label{noise}
E^{\mathrm{noisy}}_{i,j} = E_{i,j} + \eta_{i,j},
\qquad
\eta_{i,j} \sim \mathcal{N}\left(0,\sigma ^2\right),
\end{equation}
where $E_{i,j}$ denotes the noise-free measurement at $(\boldsymbol{x_i},t_j)$ and $\eta_{i,j}$ is the corresponding noise added.  $\sigma$ denotes the standard deviation of the noise, which is determined by setting to a given level the signal-to-noise ratio \(\left(\mathrm{SNR}\right)\) :
\begin{equation}
\mathrm{SNR}
=
10\log_{10}
\left(
\frac{\frac{1}{mn}{\sum_{i=1}^{m}\sum_{j=1}^{n}E_{ij}^{2}}}{\sigma^{2}}
\right).
\end{equation}
The reconstruction performance of SVPINO is evaluated with \(\mathrm{SNR}\)  of $20$, $30$, $40$, $50$ and $60~ \mathrm{dB}$ and shown in Table. \ref{tab:snr_robustness}.
For each noise variance $\sigma$, the evaluation is repeated five times and the average value is presented.
As the noise level \(\mathrm{SNR}\) decreases from $60 \mathrm{dB} $to $20 \mathrm{dB}$, $L_2$RE increases  from $1.105\cdot10^{-2}$ to $1.571\cdot10^{-1}$.

\begin{table}[pos=!htbp]
\centering
\caption{Reconstruction performance of the proposed model under different \(\mathrm{SNR}\)}
\label{tab:snr_robustness}
\small
\renewcommand{\arraystretch}{1.15}

\begin{tabular}{lccccccc}
\toprule
$\mathrm{SNR}$  $(\mathrm{dB})$
& Noise-free
& 60
& 50
& 40
& 30
& 20 \\
\midrule

$l_2\mathrm{RE}$
& $1.103\cdot10^{-2}$ 
& $1.105\cdot10^{-2}$ 
& $1.115\cdot10^{-2}$ 
& $1.218\cdot10^{-2}$ 
& $2.129\cdot10^{-2}$ 
& $1.571\cdot10^{-1}$  \\

$\mathrm{RMSE\ }$
& $1.685\cdot10^{-4}$
& $1.688\cdot10^{-4}$
& $1.705\cdot10^{-4}$
& $1.866\cdot10^{-4}$
& $3.278\cdot10^{-4}$
& $2.386\cdot10^{-4}$ \\

\bottomrule
\end{tabular}
\end{table}

\subsubsection{Model performance with missing sensors}\label{}

In addition, we explore the influence of missing sensors on model reconstruction performance. We first investigate the reconstruction performance of  SVPINO,
when $2, 6, 10,$ or $14$ sensors are missing.
The influence of random sensor dropout during the training process is also investigated, which randomly drops $1$ to $10$ sensors from the measurement input.  As illustrated in Table. \ref{tab:missing_sensor}, random dropout sensors during training not only enhance the robustness of SVPINO to missing sensors, but also improves  performance when all sensors are available.
This may be because random sensor dropout enforces SVPINO to learn better to interpolate the data for unmeasured locations and time instances.
\begin{table}[pos=!htbp]
\centering
\caption{Reconstruction performance of the SVPINO under different numbers of missing sensors.}
\label{tab:missing_sensor}
\renewcommand{\arraystretch}{1.15}
\setlength{\tabcolsep}{8pt}

\begin{tabular}{ccccc}
\toprule
\multirow{2}{*}{\shortstack{Number of\\missing sensors}}
& \multicolumn{2}{c}{No dropout during training}
& \multicolumn{2}{c}{Dropout during training} \\
\cmidrule(lr){2-3}
\cmidrule(lr){4-5}
&$l_2\mathrm{RE}$ & $\mathrm{RMSE\ }$
&$l_2\mathrm{RE}$ & $\mathrm{RMSE\ }$ \\
\midrule
0  & $1.103\cdot10^{-2}$& $1.685\cdot10^{-4}$ & $1.021\cdot10^{-2}$ & $1.599\cdot10^{-4}$ \\
2  & $1.528\cdot10^{-2}$ & $2.336\cdot10^{-4}$ & $1.039\cdot10^{-2}$ & $1.626\cdot10^{-4}$ \\
6  &$1.563\cdot10^{-2}$ & $2.389\cdot10^{-4}$ & $1.079\cdot10^{-2}$ & $1.682\cdot10^{-4}$ \\
10  & $1.610\cdot10^{-2}$ & $2.458\cdot10^{-4}$ & $1.119\cdot10^{-2}$ & $1.742\cdot10^{-4}$ \\
14  & $1.672\cdot10^{-2}$ & $2.557\cdot10^{-4}$ & $1.187\cdot10^{-2}$ & $1.845\cdot10^{-4}$  \\
\bottomrule
\end{tabular}
\end{table}

\FloatBarrier
\subsection{2D complex geometry cases with partially unknown physics}\label{}

\begin{figure}[pos=!htbp]
	\centering
	\includegraphics[width=0.75\textwidth]{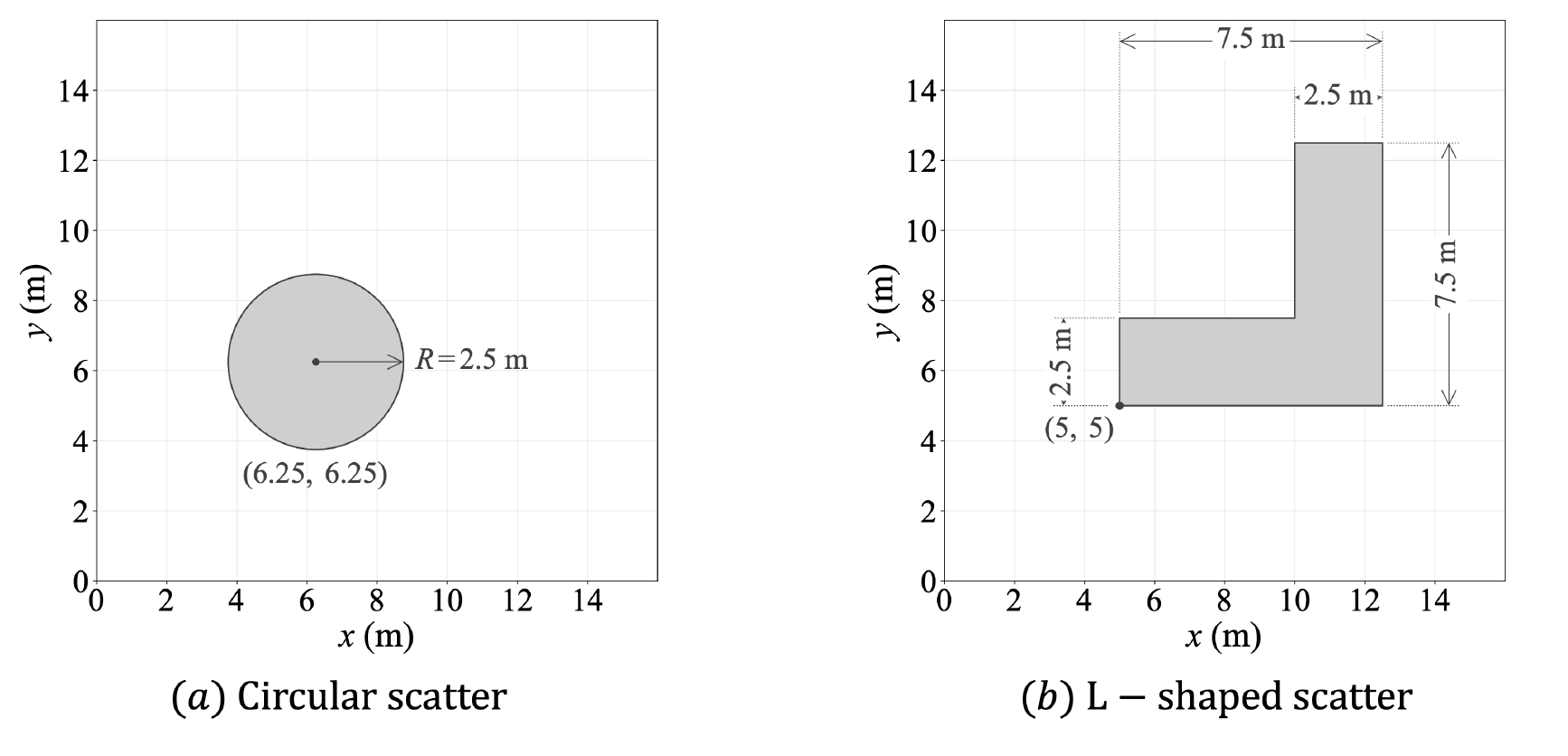}
	\caption{Geometries of the circular and L-shaped scatterers..}
	\label{fig:2dscatter}
\end{figure}
\subsubsection{Circular scatterer}\label{}
\begin{figure}[pos=!htbp]
	\centering	\includegraphics[width=\textwidth]{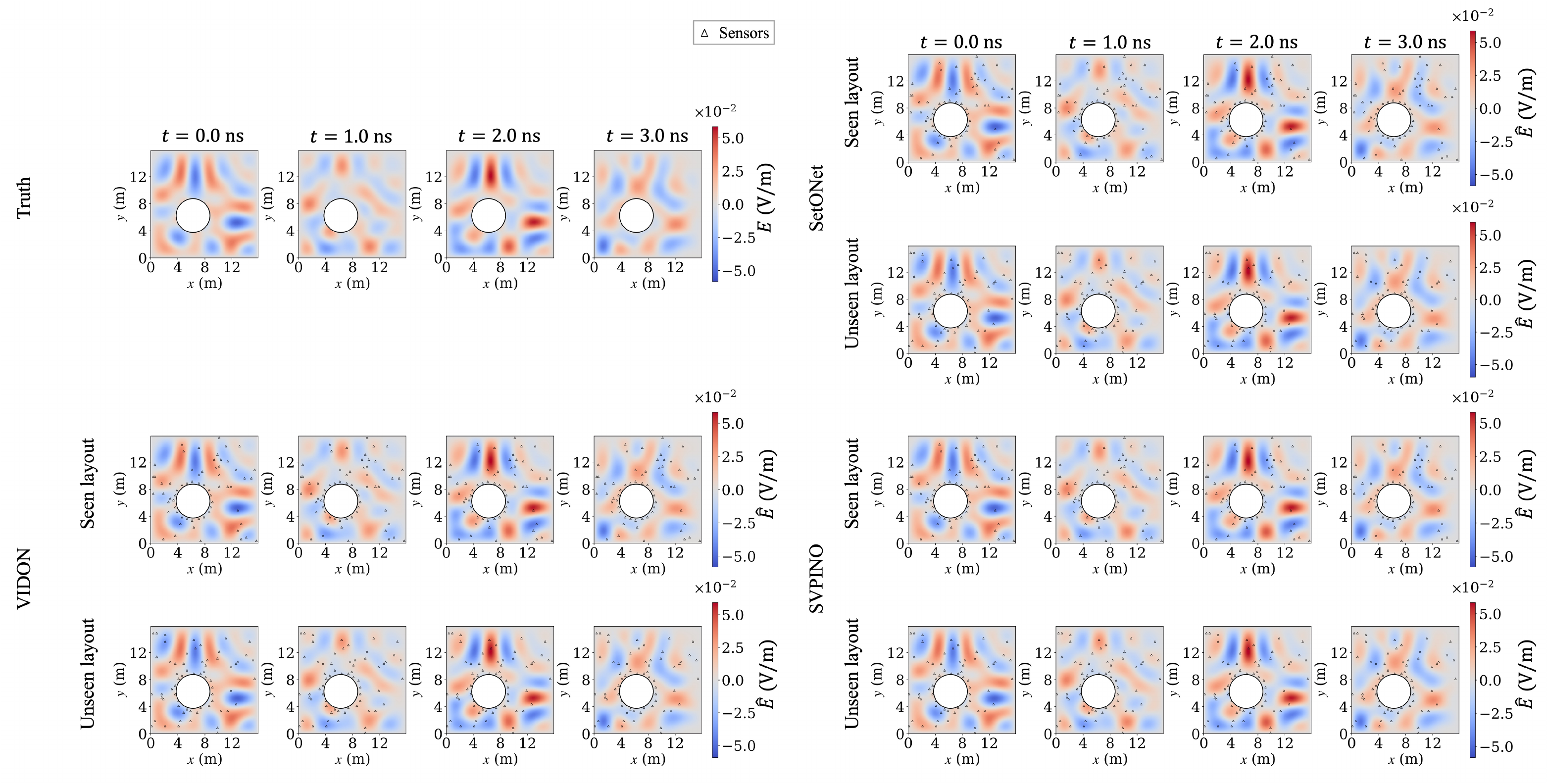}
	\caption{Reconstruction results of different models for the circular scatterer case  under seen and unseen sensor layouts at $ t=0.0,1.0,2.0$, and $3.0\,\mathrm{ns}$.}
	\label{fig:CYLvary}
\end{figure}

\begin{figure}[pos=!htbp]
	\centering
	\includegraphics[width=0.825\textwidth]{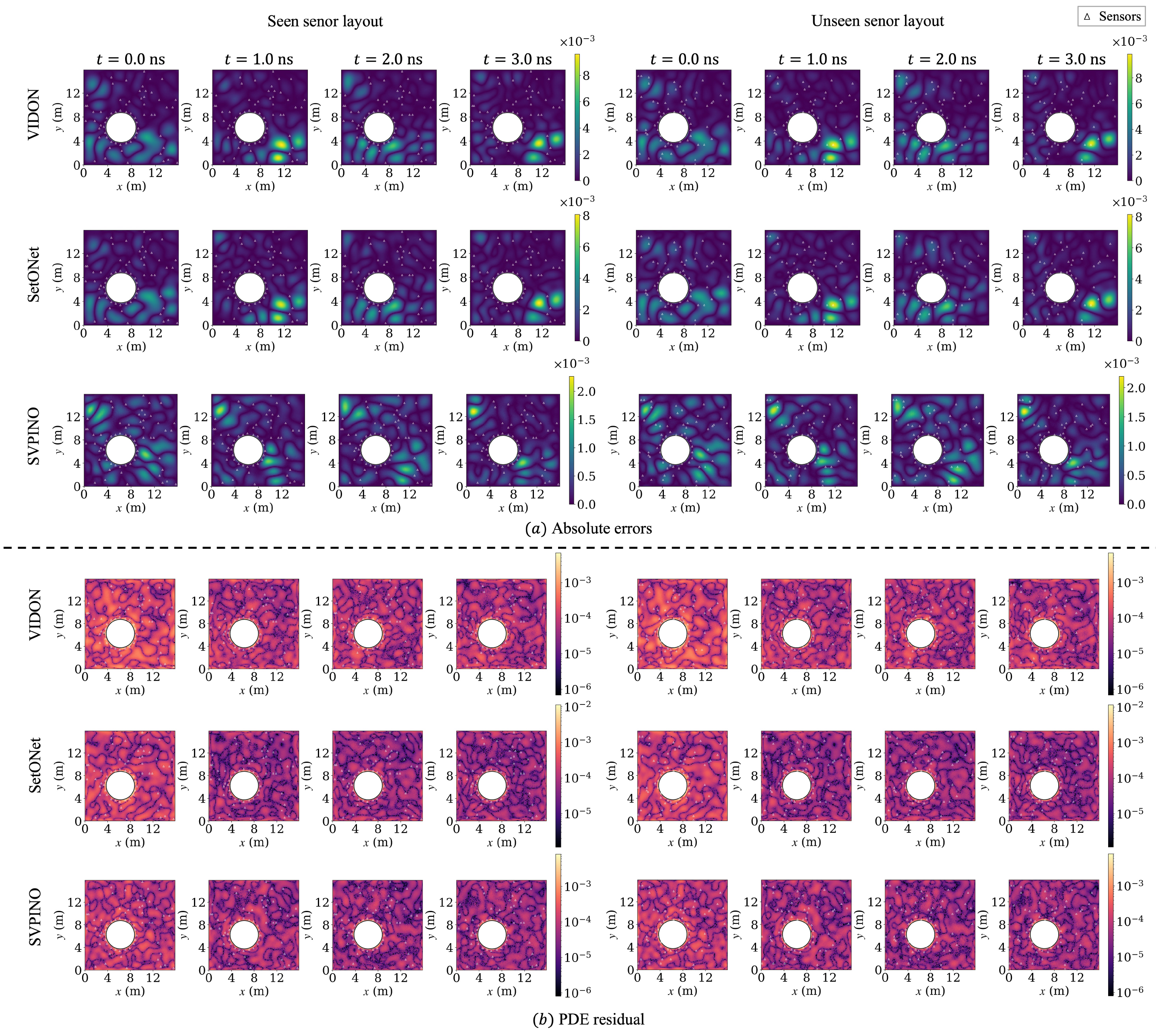}
	\caption{Absolute errors and PDE residuals of models trained with the physics-informed learning pipeline including physics-consistent data augmentation under seen and unseen sensors layout.$(a)$ Absolute errors of models at $t=0.0,1.0,2.0$, and $3.0~\mathrm{ns}$.\,$(b)$ PDE residual on a logarithmic scale at~$t=0.0,1.0,2.0$, and $3.0~\mathrm{ns}$.}
	\label{fig:CYLerror}
\end{figure}

To verify the effectiveness of SVPINO in 2D cases with complex geometries and partially unknown physics, we first considered a single circular scatterer case. The geometry of the computational domain is illustrated in Fig. \ref{fig:2dscatter}, where $x,y\in(0,15.875\,\mathrm{m})$ and the radius of the circular scatterer $R=2.5~\mathrm{m}$. 
The ground truth evolution of the electric field is obtained using the finite-difference time-domain method on a $128 \times 128$ {with a spatial step of $\Delta x = 0.125\,\mathrm{m}$ and a time step of $\Delta t = 0.05\,\mathrm{ns}$.}
In this case, the geometry of the scatterer is known, while the physical parameters of the scatter are unknown. 
Hence, the boundary conditions at the scatterer boundary are unknown.
We aim to reconstruct the field outside the scatter based on measurements from sensors that are distributed outside the circular region. 
For this circular scatterer with unknown parameters, we adjusted the sensor placement strategy. Instead of randomly selecting sensor positions across the entire computational domain, we placed $20$ sensors around the scatter, while other sensor locations are randomly sampled from a uniform distribution.
The training dataset contains $26000$ time windows from $520$ simulations.
The sampling time step is set to $1.0~\mathrm{ns}$ and the overall time window is set to $T=6.0~\mathrm{ns}$.
The reconstructed electric field provided by the models under varying sensor layouts is presented in Fig. \ref{fig:CYLvary} and \ref{fig:CYLerror}. Compared to the baseline models, the proposed SVPINO shows better reconstruction performance in generalizing to new measurements and unseen sensor layouts. The results show that the errors are mainly distributed around the scatterer, whose physical parameters are unknown. The corresponding reconstruction accuracy of the models is summarized in Table. The $l_2\mathrm{RE\ }$ and $\mathrm{RMSE}$ are evaluated across $121$ temporal snapshots. 
The time interval between snapshots is $\Delta t = 0.05\,\mathrm{ns}$.
The proposed SVPINO achieves the lowest reconstruction on both seen and unseen layouts. 

\begin{table}[pos=!htbp]
\centering
\caption{Comparison of different models in the 2D complex geometry cases.}
\label{tab:comparison}

\small
\renewcommand{\arraystretch}{1.18}

\begin{tabular*}{0.9\textwidth}{
@{\extracolsep{\fill}}
l
c
>{\centering\arraybackslash}p{0.18\textwidth}
>{\centering\arraybackslash}p{0.18\textwidth}
>{\centering\arraybackslash}p{0.18\textwidth}
@{}
}
\toprule

\multirow{2}{*}{ {Model}}
&\multirow{2}{*}{ {Parameters $(\mathrm{M})$}}
& \multicolumn{1}{c}{ {Physics-informed learning}}
& \multicolumn{2}{c}{
    \shortstack{ {Physics-informed \&}\\
                 {physics-consistent data augmentation learning}}
} \\

\cmidrule(lr){3-3}
\cmidrule(lr){4-5}
& 
& \multicolumn{1}{c}{Fixed}
& \multicolumn{1}{c}{Fixed}
& \multicolumn{1}{c}{Unseen} \\

\midrule

\multicolumn{5}{c}{Circular scatterer case} \\
\midrule

DeepONet
& $1.234$
& $8.081 \cdot 10^{-2}$ 
& ---
& ---
 \\

NOMAD
& $1.144$
& $4.443 \cdot 10^{-2}$ 
& ---
& --- \\

VIDON
& $1.755$
& $9.563 \cdot 10^{-2}$ 
& $9.960 \cdot 10^{-2}$ 
& $1.003\cdot 10^{-1}$\\  

SetONet
& $1.189$
& $9.328 \cdot 10^{-2}$ 
& $9.284 \cdot 10^{-2}$ 
& $9.354 \cdot 10^{-2}$ 
\\
SVPINO
& $1.999$
& $2.962 \cdot 10^{-2}$ 
& $3.435 \cdot 10^{-2}$ 
& $3.598 \cdot 10^{-2}$ 
\\
\midrule

\multicolumn{5}{c}{L-shaped scatterer cases} \\
\midrule

DeepONet
& $1.999$
& $1.051 \cdot 10^{-1}$ 
& ---
& --- \\

NOMAD
& $1.736$
& $7.845 \cdot 10^{-2}$ 
& ---
& --- \\

VIDON
& $2.786$
& $1.189 \cdot 10^{-1}$ 
& $1.177 \cdot 10^{-1}$ 
& $1.198 \cdot 10^{-1}$ \\ 

SetONet
& $1.617$
& $1.142 \cdot 10^{-1}$ 
& $1.134 \cdot 10^{-1}$ 
& $1.154 \cdot 10^{-1}$ \\ 

SVPINO
& $2.157$
& $5.364 \cdot 10^{-2}$ 
& $5.837 \cdot 10^{-2}$ 
& $6.027\cdot 10^{-2}$ \\ 
\bottomrule
\end{tabular*}

\end{table}

\subsubsection{L-shaped scatterer}\label{}

\begin{figure}[pos=!htbp]
	\centering
	\includegraphics[width=0.85\textwidth]{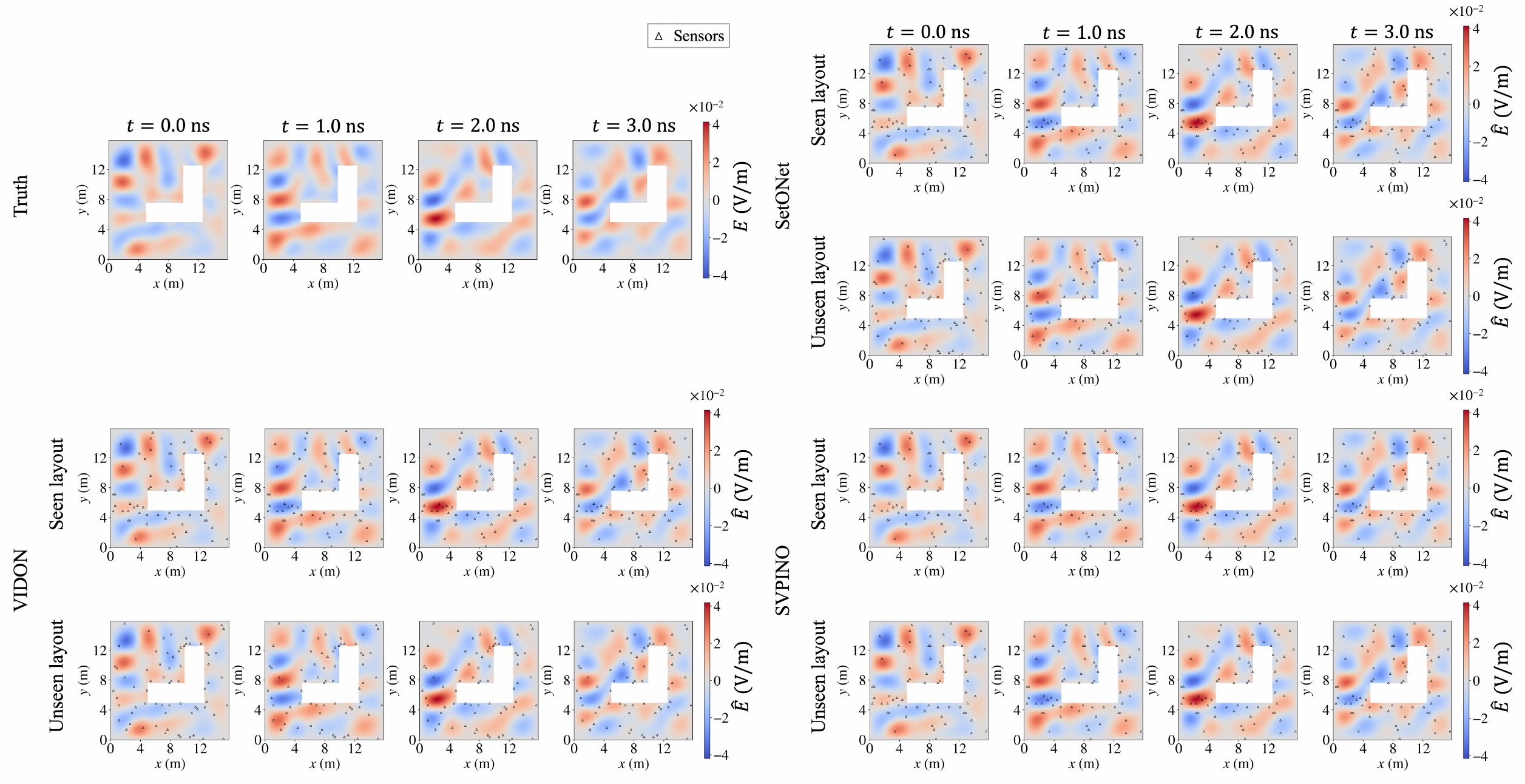}
	\caption{Reconstruction results of different models for the L-shape scatterer case  under seen and unseen sensor layouts at $ t=0.0,1.0,2.0$, and $3.0\,\mathrm{ns}$.}
	\label{fig:Lvary}
\end{figure}

\begin{figure}[pos=!htbp]
	\centering
	\includegraphics[width=0.775\textwidth]{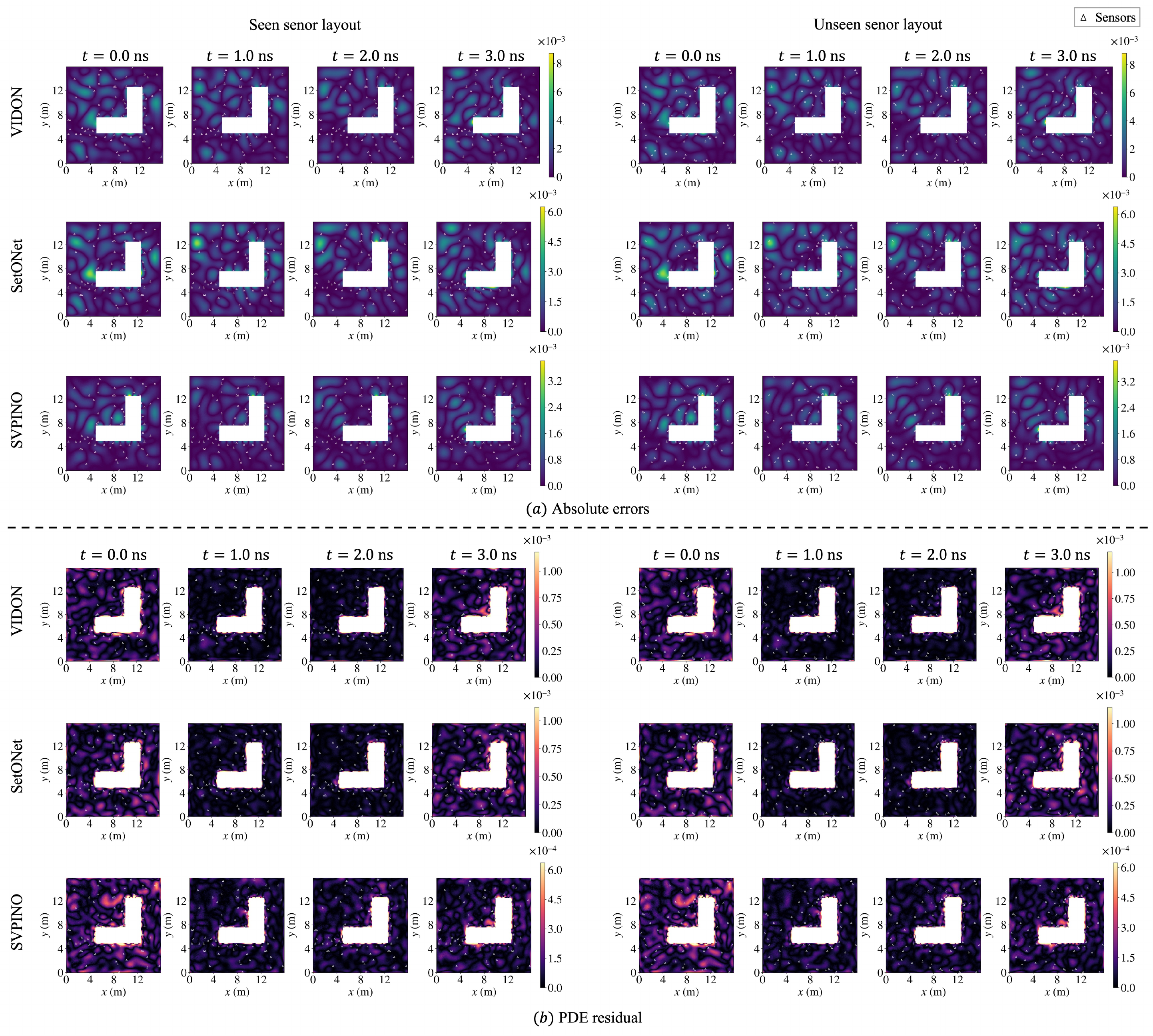}
	\caption{Absolute errors and PDE residuals of models trained with physics-informed learning using physics-consistent data augmentation under seen and unseen sensors layout.$(a)$ Absolute errors of models at $t=0.0,1.0,2.0$, and $3.0~\mathrm{ns}$.\;$(b)$ PDE residual on a logarithmic scale at~$t=0.0,1.0,2.0$, and $3.0~\mathrm{ns}$.}
	\label{fig:Lerror}
\end{figure}

The case with L-shaped scatterer is also considered next.
The geometry of computational domain is illustrated in Fig. \ref{fig:2dscatter}, where $x,y\in(0,15.875\,\mathrm{m})$. 
The physical parameters of the scatter are unknown, and we aim to reconstruct the field outside the scatters based on measurements from sensors that are distributed outside.
For this case, we placed $24$ sensors around the scatter, while other $46$ sensor locations are randomly sampled from a uniform distribution.
The training dataset contains $26000$ time windows from $520$ simulations.
The sampling time step is set to $1.0~\mathrm{ns}$ and the overall time window $T=6.0~\mathrm{ns}$.
Fig. \ref{fig:Lvary} and \ref{fig:Lerror} show the field reconstruction results of the models with varying sensor layouts.
The $l_2\mathrm{RE\ }$ of models trained with physics-informed learning and physics-consistent data augmentation learning is summarized in Table. \ref{tab:comparison}. The L-shaped scatter case further highlights the effectiveness of the proposed SVPINO and the corresponding training strategy.





\FloatBarrier
\section{Discussion and conclusion}\label{FIN}
In this paper, we have proposed SVPINO, a physics-informed neural operator for spatial-temporal electric field reconstruction.
By introducing a permutation-invariant attention based aggregation mechanism based structure, the proposed model can handle sparse measurements form varying sensor layouts and numbers of sensors. The proposed physics-consistent data augmentation-based learning pipeline enables the models to generalize to unseen sensor layouts, even when sparse measurement data from only a single layout are available for training.
The effectiveness of the proposed model and training method is demonstrated in four electric field reconstruction cases.
Furthermore, robustness to sensor layouts and sensor dropout is investigated,.
Possible directions for future work include the extension of the proposed method to 3D electromagnetic problems and the validation of its performance using experimental measurement data. Furthermore, the combination of the proposed reconstruction method  with adaptive sensor placement strategies to enhance sensing efficiency and reconstruction accuracy is also an important direction for future research.
It can be easily adapted to other physical field reconstruction problems governed by PDEs, which is also interesting to be explored in the future.

\section*{CRediT authorship contribution statement}

\textbf{Shiyuan:} Writing -- original draft, Software, 
Methodology, Validation, Investigation, Formal analysis, Visualization, Conceptualization; 
\textbf{Sebastian Mauricio Salas Laurens:} Writing -- review \& editing, Methodology, Validation, Investigation, Formal analysis, Conceptualization; 
\textbf{Amritam Das:} Writing -- review \& editing, Methodology, Supervision, Conceptualization, Project administration, Funding acquisition; 
\textbf{Roland Tóth:} Writing -- review \& editing, Methodology, Supervision, Conceptualization, Project administration, Funding acquisition.

\section*{Data and code availability}
Data and code will be made available on request.

\section*{Acknowledgements}

This project has received funding from the
European Union’s EU Framework Programme
for Research and Innovation Europe Horizon
(Grant Agreement No. 101169295, for Doctoral Candidates 1-15) and DMU (De Montfort University, for Doctoral Candidate 16).
Project website: https://pattern-dn.eu/.

\appendix
\section{Appendix}
\subsection{Implementation details}
\label{app:implementation}

In this appendix, the hyperparameters and training configurations for the presented  results are summarized in Tables \ref{tab:hyperparameters}-\ref{tab:hyperparameterscircular}. An exponential warm-up strategy is employed at the beginning of the training process. Specifically, $\lambda_{\mathrm{r}}$ increases exponentially from $1\times10^{-3}$ to $4$ and is subsequently kept constant at $4$. The source code will be made publicly available upon acceptance of this manuscript.

\begin{table*}[pos=!h]
\centering
\caption{Hyperparameters and training configurations of models in the  1D wave equation study.}
\label{tab:hyperparameters}
\resizebox{0.93\columnwidth}{!}{%
\begin{tabular}{lccccc}
\toprule
\multirow{1}{*}{Hyperparameter}
& \multirow{1}{*}{DeepONet}
& \multirow{1}{*}{NOMAD}
& \multirow{1}{*}{VIDON}
& \multirow{1}{*}{SetONet} 
& \multirow{1}{*}{SVPINO}\\
\midrule

Parameters $(\mathrm{M})$
& 0.276
& 0.193
& 0.546
& 0.322
& 0.609 \\

Number of neurons per hidden layer (Trunk)
& 128-128-128-128
& -
& 128-128-128-128
& 128-128-128-128
& 128-128 \\

Number of neurons per hidden layer (Branch)
& 256-256-256
& 256-256
& -
& -
& - \\

Number of neurons per hidden layer (Nonlinear decoder)
& -
& 128-128-128
& -
& -
& 128-128-128 \\

Latent dimension $d_l$
& -
& -
& 64
& 64
& 64 \\

Attention head~$N_{head}$
& -
& -
& 4
& 4
& 2 \\

Number of learnable queries $N_{pool}$
& -
& -
& -
& 4
& 4 \\

Activation function
& GELU
& GELU
& GELU
& GELU
& GELU \\

Augmentation start epoch
& --
& --
& $2000$
& $2000$
& $2000$ \\

Weights for physics-informed loss $\lambda_r-\lambda_b-\lambda_m$
& $4-1-1$
& $4-1-1$
& $4-1-1$
& $4-1-1$
& $4-1-1$ \\

Weights for physics-consistent data augmentation loss $\lambda_r^{aug}-\lambda_b^{aug}-\lambda_m^{aug}$
& $4-1-1$
& $4-1-1$
& $4-1-1$
& $4-1-1$
& $4-1-1$ \\

Batch size
& $64$
& $64$
& $64$
& $64$
& $64$ \\

\bottomrule
\end{tabular}%
}
\end{table*}

\begin{table*}[pos=!h]
\centering
\caption{Hyperparameters and training configurations for all baselines and the proposed models in the 2D wave equation study.}
\label{tab:hyperparameters2d}
\resizebox{0.93\columnwidth}{!}{%
\begin{tabular}{lccccc}
\toprule
\multirow{1}{*}{Hyperparameter}
& \multirow{1}{*}{DeepONet}
& \multirow{1}{*}{NOMAD}
& \multirow{1}{*}{VIDON}
& \multirow{1}{*}{SetONet} 
& \multirow{1}{*}{SVPINO}\\
\midrule

Parameters $(\mathrm{M})$
& 1.144
& 0.863
& 1.680
& 0.925
& 1.449 \\

Number of neurons per hidden layer (Trunk)
& 300-300-300-300
& -
& 300-300-300-300
& 300-300-300-300
& 256-256 \\

Number of neurons per hidden layer (Branch)
& 400-400-400-400
& 400-400-400
& -
& -
& - \\

Number of neurons per hidden layer (Nolinear decoder)
& -
& 400-200-200
& -
& -
& 400-200-200 \\

Latent dimension $d_l$
& -
& -
& 96
& 96
& 96 \\

Attention head~$N_{head}$
& -
& -
& 4
& 4
& 2 \\

Number of learnable queries ($N_{pool}$)
& -
& -
& -
& 8
& 8 \\

Activation function
& GELU
& GELU
& GELU
& GELU
& GELU \\

Augmentation start epoch
& --
& --
& $900$
& $900$
& $900$ \\

Weights for physics-informed loss $\lambda_r-\lambda_b-\lambda_m$
& $5-1-1$
& $5-1-1$
& $5-1-1$
& $5-1-1$
& $5-1-1$ \\

Weights for physics-consistent data augmentation loss $\lambda_r^{aug}-\lambda_b^{aug}-\lambda_m^{aug}$
& $5-1-1$
& $5-1-1$
& $5-1-1$
& $5-1-1$
& $5-1-1$ \\

Batch size
& $128$
& $128$
& $128$
& $128$
& $128$ \\

\bottomrule
\end{tabular}%
}
\end{table*}

\begin{table*}[pos=!h]
\centering
\caption{Hyperparameters and training configurations for all baselines and the proposed models in the circular scatter study.}
\label{tab:hyperparameterscircular}
\resizebox{0.93\columnwidth}{!}{%
\begin{tabular}{lccccc}
\toprule
\multirow{1}{*}{Hyperparameter}
& \multirow{1}{*}{DeepONet}
& \multirow{1}{*}{NOMAD}
& \multirow{1}{*}{VIDON}
& \multirow{1}{*}{SetONet} 
& \multirow{1}{*}{SVPINO}\\
\midrule

Parameters $(\mathrm{M})$
& 1.234
& 1.144
& 1.755
& 1.189
& 1.999 \\

Number of neurons per hidden layer (Trunk)
& 300$\times$5
& -
& 300$\times$5
& 300$\times$5
& 256-256 \\

Number of neurons per hidden layer (Branch)
& 400-400-400-400
& 400-400-400-400
& -
& -
& - \\

Number of neurons per hidden layer (Nolinear decoder)
& -
& 300$\times$5
& -
& -
& 300$\times$5 \\

Latent dimension $d_l$
& -
& -
& 96
& 96
& 96 \\

Attention head~$N_{head}$
& -
& -
& 4
& 4
& 2 \\

Number of learnable queries ($N_{pool}$)
& -
& -
& -
& 8
& 8 \\

Activation function
& GELU
& GELU
& GELU
& GELU
& GELU \\

Augmentation start epoch
& --
& --
& $900$
& $900$
& $900$ \\

Weights for physics-informed loss $\lambda_r-\lambda_b-\lambda_m$
& $5-1-1$
& $5-1-1$
& $5-1-1$
& $5-1-1$
& $5-1-1$ \\

Weights for physics-consistent data augmentation loss $\lambda_r^{aug}-\lambda_b^{aug}-\lambda_m^{aug}$
& $5-1-1$
& $5-1-1$
& $5-1-1$
& $5-1-1$
& $5-1-1$ \\

Batch size
& $128$
& $128$
& $128$
& $128$
& $128$ \\

\bottomrule
\end{tabular}%
}
\end{table*}

\begin{table*}[pos=!h]
\centering
\caption{Hyperparameters and training configurations for all baselines and the proposed models in the L-shape scatter study.}
\label{tab:hyperparameterscircular}
\resizebox{0.93\columnwidth}{!}{%
\begin{tabular}{lccccc}
\toprule
\multirow{1}{*}{Hyperparameter}
& \multirow{1}{*}{DeepONet}
& \multirow{1}{*}{NOMAD}
& \multirow{1}{*}{VIDON}
& \multirow{1}{*}{SetONet} 
& \multirow{1}{*}{SVPINO}\\
\midrule

Parameters $(\mathrm{M})$
& 1.999
& 1.736
& 2.786
& 1.617
& 2.157 \\

Number of neurons per hidden layer (Trunk)
& 300$\times$6
& -
& 300$\times$6
& 300$\times$6
& 256-256 \\

Number of neurons per hidden layer (Branch)
& 400-400-400-400
& 400-400-400-400
& -
& -
& - \\

Number of neurons per hidden layer (Nolinear decoder)
& -
& 300$\times$5
& -
& -
& 300$\times$5 \\

Latent dimension $d_l$
& -
& -
& 96
& 96
& 96 \\

Attention head~$N_{head}$
& -
& -
& 8
& 4
& 2 \\

Number of learnable queries ($N_{pool}$)
& -
& -
& -
& 8
& 8 \\

Activation function
& GELU
& GELU
& GELU
& GELU
& GELU \\

Augmentation start epoch
& --
& --
& $900$
& $900$
& $900$ \\

Weights for physics-informed loss $\lambda_r-\lambda_b-\lambda_m$
& $5-1-1$
& $5-1-1$
& $5-1-1$
& $5-1-1$
& $5-1-1$ \\

Weights for physics-consistent data augmentation loss $\lambda_r^{aug}-\lambda_b^{aug}-\lambda_m^{aug}$
& $5-1-1$
& $5-1-1$
& $5-1-1$
& $5-1-1$
& $5-1-1$ \\

Batch size
& $128$
& $128$
& $128$
& $128$
& $128$ \\

\bottomrule
\end{tabular}%
}
\end{table*}

\FloatBarrier
\printcredits

\bibliographystyle{unsrt}

\bibliography{cas-refs}



\end{document}